\documentclass[10pt]{article} 
\usepackage[preprint]{tmlr}

\usepackage{amsmath,amsfonts,bm}

\def\eqref#1{equation~\ref{#1}}

\def\1{\bm{1}}

\DeclareMathAlphabet{\mathsfit}{\encodingdefault}{\sfdefault}{m}{sl}
\SetMathAlphabet{\mathsfit}{bold}{\encodingdefault}{\sfdefault}{bx}{n}

\DeclareMathOperator*{\argmin}{arg\,min}

\definecolor{MyGreen}{cmyk}{0.95, 0.05, 0.95, 0.05}
\usepackage[
   colorlinks%
   ,plainpages=false
   ,hypertexnames=true
   ,naturalnames
   ,hyperindex
   ,backref=page
   ,citecolor=MyGreen 
   ,urlcolor=blue
   ,pdfauthor={}
   ,pdftitle={}
   ,pdfsubject={}
   ,breaklinks=true
]{hyperref}
\usepackage{url}

\title{Binary Imbalanced Classification under Random Classification Noise}

\author{\name Dimitrios I.~Diochnos \email diochnos@ou.edu \\
      \addr School of Computer Science\\
      University of Oklahoma\\
      Norman, OK, USA
      \AND
      \name Keng-Hung Steven Lin \email 
      khslin@ntu.edu.tw \\
      \addr Graduate Institute of Communication Engineering\\ 
      National Taiwan University\\ 
      Taipei City, Taiwan
      \AND
      \name Ting-Hung Yu \email thyu@gs.ncku.edu.tw\\
      \addr Department of Statistics and Data Science\\ 
      National Cheng Kung University\\ 
      Tainan City, Taiwan
      }

\def\month{11}  
\def\year{2026} 
\def\openreview{\url{https://openreview.net/forum?id=XXXX}} 

\newif\ifproofsinline
\proofsinlinetrue

\newif\ifincludenoisecomparison
\includenoisecomparisonfalse
\newif\ifmarknoisecomparison
\marknoisecomparisontrue

\usepackage{pstricks}
\psset{unit=1cm}
\psset{linewidth=0.05}%
\psset{fillstyle=solid}%
\usepackage[off]{auto-pst-pdf}
\usepackage{microtype}

\usepackage[
  english 
  , ruled 
  , linesnumbered 
  , lined 
]{algorithm2e}
\newcommand{\assign}{\ensuremath{\leftarrow}\xspace}

\SetCommentSty{mycommfont}

\usepackage{xspace}
\usepackage{amsmath}
\usepackage{amsthm}
\usepackage{nicefrac,psfrag}
\usepackage{upgreek,marvosym,subfigure}
\usepackage{thm-restate}
\usepackage{bm}
\usepackage{multirow}
\makeatletter
\@ifundefined{newcounteralias}{}{%
  \renewcommand\thmt@autorefsetup{\@xa\def\csname\thmt@envname autorefname\@xa\endcsname\@xa{\thmt@thmname}}%
}
\makeatother
\newtheorem{theorem}{Theorem}[section]
\newtheorem{lemma}[theorem]{Lemma}
\newtheorem{proposition}[theorem]{Proposition}
\newtheorem{corollary}[theorem]{Corollary}
\newtheorem{fact}[theorem]{Fact}
\newtheorem{definition}[theorem]{Definition}
\newtheorem{remark}[theorem]{Remark}

\usepackage{nicefrac}
\usepackage{comment}
\usepackage{paralist}
\usepackage{upgreek}
\usepackage{booktabs}

\newcommand*{\boldone}{\text{\usefont{U}{bbold}{m}{n}1}}
\newcommand{\charfunc}[1]{\ensuremath{\boldone\left\{#1\right\}}\xspace}

\newcommand{\abs}[1]{\left\lvert#1\right\rvert}

\newcommand{\seq}[1]{\ensuremath{\left(#1\right)}\xspace}

\newcommand{\growth}[1]{\ensuremath{\Pi_{\Hh}\left(#1\right)}\xspace}

\newcommand{\algo}{\ensuremath{\mathcal{A}}\xspace}
\newcommand{\XX}{\ensuremath{\mathcal{X}}\xspace} 
\newcommand{\YY}{\ensuremath{\mathcal{Y}}\xspace} 

\newcommand{\posex}{\ensuremath{1}\xspace}
\newcommand{\negex}{\ensuremath{0}\xspace}

\newcommand{\DD}{\ensuremath{D}\xspace} 

\newcommand{\Cc}{\ensuremath{\mathcal C}\xspace}

\newcommand{\Hh}{\ensuremath{\mathcal{H}}\xspace} 

\newcommand{\OO}[1]{\ensuremath{\mathcal O\left(#1\right)}\xspace}

\newcommand{\OOs}[1]{\ensuremath{\widetilde{\mathcal O}\left(#1\right)}\xspace}

\newcommand{\prob}[1]{\ensuremath{\mathbb{P}\left( #1 \right)}\xspace}
\newcommand{\probsub}[2]{\ensuremath{\mathbb{P}_{#1}\left( #2 \right)}\xspace}
\newcommand{\expected}[1]{\ensuremath{\mathbb{E}\left[#1\right]}\xspace}
\newcommand{\expectedsub}[2]{\ensuremath{\mathbb{E}_{#1}\left[#2\right]}\xspace}

\newcommand{\naturalexp}[1]{\ensuremath{\mbox{\textsl{exp}}\left(#1\right)}\xspace}

\newcommand{\arisk}[2]{\ensuremath{R_{#1}\left(#2\right)}\xspace}
\newcommand{\aemprisk}[2]{\ensuremath{\widehat{R}_{#1}\left(#2\right)}\xspace}
\newcommand{\oracle}{\ensuremath{\textsl{EX}\left(c, \DD\right)}\xspace}
\newcommand{\rcnoracle}{\ensuremath{\textsl{EX}_{\textsl{\textcolor{purple}{RCN}}}^{\eta}\left(c, \DD\right)}\xspace}

\newcommand{\aprecision}[2]{\ensuremath{\textnormal{\textsc{Prec}}_{#1}\left(#2\right)}\xspace}
\newcommand{\arecall}[2]{\ensuremath{\textnormal{\textsc{Rec}}_{#1}\left(#2\right)}\xspace}

\newcommand{\sample}{\ensuremath{S}\xspace}

\newcommand{\comp}[1]{\ensuremath{\Lambda_{\Hh}\left(#1\right)}\xspace}
\newcommand{\muc}[2]{\ensuremath{m_{\mathrm{UC}}\left(#1, #2\right)}\xspace}
\newcommand{\FN}[1]{\ensuremath{\mathrm{FN}(#1)}\xspace}
\newcommand{\FP}[1]{\ensuremath{\mathrm{FP}(#1)}\xspace}
\newcommand{\TP}[1]{\ensuremath{\mathrm{TP}(#1)}\xspace}

\makeatletter
\ifPreview
  \let\Hy@FirstPageHook\relax
  \let\Hy@EveryPageAnchor\relax
\fi
\makeatother

\begin{document}

\maketitle

\begin{abstract}
We study binary classification in Leslie Valiant's Probably Approximately Correct (PAC) model of learning~\citep{PAC:Valiant} with the additional requirements of establishing high recall and high precision.
We do so when the training examples have been corrupted by random classification noise as in the model by~\citet{Noise:Misclassification} and neither the noise rate $\eta<1/2$ nor the minority-class prevalence $p$ is known ahead of time.
Under the assumption that a hypothesis space \Hh of finite VC dimension is at least as expressive as the concept class~\Cc (that is, $\Cc \subseteq \Hh$) applying a single time the empirical risk minimization (ERM) principle, we isolate the noise rate $\eta$ within an interval of prescribed length.  Furthermore, we provide an adaptive refinement procedure that yields two-sided, constant-factor bounds on $p$.
Composing these estimates with a final application of ERM yields a hypothesis that satisfies the PAC requirements for risk at most $\varepsilon$, recall at least $1-\gamma$, and precision at least $1-\vartheta$ with high probability.
For VC dimension $d$, our procedure uses $\OOs{d/(\min\{\varepsilon,\gamma p,\vartheta p\}^2(1-2\eta)^2)}$ noisy examples; for finite $\Hh$, $d$ is replaced by $\ln\abs{\Hh}$, and $\OOs{\cdot}$ ignores poly-logarithmic factors.
\end{abstract}

\section{Introduction}\label{sec:introduction}
Judging by the plethora of real-world applications, \emph{supervised learning} is arguably the most important paradigm in machine learning. 
In this framework the most common case is \emph{batch learning}, where the learner has access to training examples ahead of time and uses them to form a useful hypothesis for some underlying phenomenon. This idea has been studied within Leslie Valiant's \emph{Probably Approximately Correct (PAC)} model~\citep{PAC:Valiant,PAC:Occam,PAC:Four-Germans}, where the learner aims to approximate the ground truth function with high probability under the assumption that the distribution 
will not change between training and deployment.

From the early days of PAC learning there has been 
interest in formulating useful hypotheses in “difficult’’ situations for the learner. A paradigmatic case is constructing a \emph{good} hypothesis -in PAC terminology- when the algorithm processes data corrupted by \emph{noise}. An important model is label noise, e.g., when a learner studies a concept with guidance from a fallible teacher. In their seminal work, \citet{Noise:Misclassification} introduced random classification noise (RCN; see also~\citealp{Book:Noise}), where the label attached to each training example is flipped independently with probability~$\eta$. Many other noise models and results exist, restricted to labels, attributes, or both, with a non-exhaustive list including the work of~\citet{PAC:Noise:Valiant,PAC:Noise:Malicious,PAC:Noise:Attribute:SV,PAC:Noise:Attribute:Sloan,PAC:Noise:FourTypes:Sloan,PAC:Noise:SampleComplexity,PAC:Noise:DifferentRates,SSL:co-training,PAC:Noise:SQ,PAC:Noise:SampleEfficient,PAC:Noise:Nasty,PAC:Noise:Massart,Noise:Misclassification:Recent,PAC:Noise:Simon:OneSided,Noise:ClassConditional,Noise:Instance-Dependent}.

An orthogonal axis of robustness, or \emph{reliability}, concerns classification problems where datasets contain \emph{imbalanced} class proportions. Even in binary classification, imbalance is problematic: hypotheses tend to favor the majority class, potentially meeting the PAC criterion of low error rate, yet proving useless in tasks like diagnosing rare diseases, predicting catastrophic events, detecting fraud, or handling intrusions. Consequently, a large body of work evaluates hypotheses with metrics beyond error rate. Despite the broad societal impact of imbalanced learning, most studies remain experimental; see, e.g., the excellent surveys of~\citet{Imbalanced::Survey2016,Imbalanced::Future,Imbalanced:Survey:DL2019} and references therein. 
Theoretical contributions are scarce, 
and to the best of our knowledge are 
concentrated in~\citet{Imbalanced:CPM:Narasimhan18,Imbalanced:JubaLe,Imbalanced:DiochnosTrafalis,Imbalanced:Statistical:Smooth,Imbalanced:WorstCase:ThrowAway,Imbalanced:AISTATS24,Imbalanced:PAC:Mansour}. Notably,~\citet{Imbalanced:JubaLe} observed that, for a classifier with precision above $1/2$, simultaneous bounds on precision and recall are equivalent to a bound on the error rate scaled by the rate of the positive class, and derived tight sample complexity bounds for clean examples. Moreover,~\citet{Imbalanced:DiochnosTrafalis} defined PAC learning under class imbalance in the realizable case as well as in cases where an $\varepsilon$-cover can be engineered to achieve arbitrary small error rate~$\varepsilon$. 
While the work of~\citet{Imbalanced:DiochnosTrafalis} focused on high recall and high precision as metrics of rare events (imbalanced data), 
the work of \citet{Imbalanced:PAC:Mansour} has introduced PAC learning with high recall and high precision where the learning algorithm is utilizing positive examples alone.  This latter framework is more general than the one by~\citet{Imbalanced:DiochnosTrafalis} in that hypotheses are set-valued, although its sampling model and losses are different (see Section~\ref{sec:discussion:cohen}), and has applications to recommender systems and multi-label learning.
%
Also,~\citet{PrecisionRecall:Generative} define a framework that relies on a \emph{precision-recall cover}; however, their work is related to evaluating generative models and is thus not related to our work.


\paragraph{The Problem.}
The focus of our work is at the intersection of the variant of PAC learning under class imbalance and learning in the presence of random classification noise.
%
%
Training labels are corrupted by \emph{random classification noise (RCN)}: each label is flipped independently with probability $\eta<1/2$~\citep{Noise:Misclassification,Book:Noise}.
Neither $\eta$ nor the prevalence $p\in(0,1/2)$ of the positive class is known.
From noisy examples alone, the learner must return a hypothesis with risk below $\varepsilon$, recall at least $1-\gamma$, and precision at least $1-\vartheta$, simultaneously with probability at least $1-\delta$, where all three performance measures refer to a distribution that has no noise; i.e., it involves only \emph{clean} labels.

\citet{Imbalanced:DiochnosTrafalis} study this criterion with clean training labels.
Their approach reduces precision and recall guarantees to a clean error tolerance proportional to a lower bound on $p$, and estimates that bound when it is not supplied.
With noisy labels, however, the observed positive fraction estimates the quantity $p_N=\eta+(1-2\eta)p$ rather than $p$.
Our task is to obtain a prevalence estimate despite this distortion.

\paragraph{Approach and Main Result.}
We assume that $\Cc \subseteq \Hh$; that is, our hypothesis space \Hh is at least as expressive as the concept class in the sense that the target function that we want to learn appears in the hypothesis space $\Hh$.
Under RCN the smallest disagreement rate with the noisy labels equals $\eta$~\citep{Noise:Misclassification,Noise:Chapter:Fundamentals}.
Obtaining a large enough sample and performing empirical risk minimization (ERM) allows via uniform convergence to approximate $\eta$ within a sufficiently small interval around its true value with high probability.
We combine this interval with an estimate of $p_N$ to bound
$p=(p_N-\eta)/(1-2\eta)$, refining the estimates until their accuracy is sufficient relative to the unknown prevalence.
The resulting lower bound determines the accuracy of a final ERM computation.

The difficulty is that the quantity that we really need to estimate is $\Delta=p_N-\eta=p(1-2\eta)$ and we know neither $p$ nor $\eta$.
Hence, we do not know ahead of time how accurate our estimates of $p_N$ and $\eta$ need to be.
We deal with this issue by working in rounds, where in each round we halve the accuracy $\uptau$ within which we estimate $p_N$ and $\eta$.
This gives us an estimate $\widehat{\Delta}$ that is within $2\uptau$ of $\Delta$, and we stop the first time that $\widehat{\Delta}$ is large compared to $\uptau$.
At that point $\widehat{\Delta}-2\uptau$ is a lower bound on $\Delta$ that is also at least a constant fraction of $\Delta$.
Then, using in addition a lower bound and an upper bound on the noise rate (which give respectively an upper bound and a lower bound on $1-2\eta$), we obtain a lower bound $p_b$ and an upper bound $p_u$ on the prevalence $p$ that are within a constant factor of each other.
Since the number of rounds depends on the unknown quantities $p$ and $\eta$, we make sure that the same event of probability at least $1-\delta$ covers the termination of the procedure, the number of examples that it draws, and the validity of the bounds that it returns.

\begin{theorem}[Main results; informal version of Lemma~\ref{lem:samples:algorithm:noise-isolation:direct}, Theorems~\ref{thm:prevalence} and~\ref{thm:main}, and Corollary~\ref{cor:main}]\label{thm:main:informal}
Let \Cc be a concept class and let $\Hh\supseteq\Cc$ be a hypothesis space of VC dimension $d$.
Under random classification noise with an unknown noise rate $\eta<1/2$ and for an unknown prevalence $p$, the following hold with probability at least $1-\delta$; the numbers of examples are sufficient sample sizes for our procedures, stated up to logarithmic factors.
\begin{enumerate}
\item[(a)] \emph{(Noise Isolation.)} An interval of length at most $\xi$ that contains $\eta$ can be computed from $\OOs{d/\xi^2}$ examples with a single ERM computation.
\item[(b)] \emph{(Prevalence Estimation.)} Numbers $p_b\le p<p_u$ with $p_u\le 16\,p_b$ can be computed from $\OOs{d/(p^2(1-2\eta)^2)}$ examples.
\item[(c)] \emph{(Learning.)} A hypothesis $h\in\Hh$ with clean risk below $\varepsilon$, recall at least $1-\gamma$, and precision at least $1-\vartheta$ can be learned from
\begin{displaymath}
\OOs{\frac{d}{\min\{\varepsilon,\gamma p,\vartheta p\}^2\,(1-2\eta)^2}}
\end{displaymath}
examples with a number of ERM computations that is logarithmic in $1/(p(1-2\eta))$.
\end{enumerate}
For finite \Hh, (a)--(c) hold with $\ln\abs{\Hh}$ in the place of $d$.
\end{theorem}

\paragraph{Contribution and Relation to Prior Work.}
Our main contribution is the adaptive composition of noise isolation, prevalence estimation, and learning with simultaneous  guarantees under the clean (no-noise) distribution.
From~\citet{Noise:Misclassification} we use the ordering of hypotheses under RCN, their procedure for an upper bound on the noise rate, and their analysis of minimizing disagreements.
While their initial analysis is for finite hypothesis spaces, extending this analysis to hypothesis spaces of finite VC dimension is fairly simple.
From~\citet{Imbalanced:DiochnosTrafalis} we inherit the reduction through a prevalence lower bound.
We provide explicit finite-sample guarantees for obtaining that bound from \emph{noisy} examples, together with a single-ERM noise-isolation procedure and a recall-independent precision bound (Section~\ref{sec:characterization}).
The latter is in the spirit of the relation of~\citet[Theorem~1]{Imbalanced:JubaLe} between precision, recall, and error rate, and removes the restriction $\gamma\le 1/2$ and the factor $1/2$ in the tolerance of~\citet[Theorem~3.1]{Imbalanced:DiochnosTrafalis}.

Estimating unknown label-noise parameters has also been studied outside the realizable PAC setting.
\citet{Noise:Misclassification:Recent} learn under class-conditional noise with noise-corrected losses when the flip rates are given. \citet{Noise:ScottBlanchardHandy2013} and \citet{Noise:Scott2015} estimate unknown, possibly asymmetric, contamination proportions through mixture proportion estimation, with consistency guarantees and a rate of convergence under distributional conditions.
Our setting is different: we are trying to learn a deterministic target using a finite hypothesis space or a hypothesis space with finite VC dimension and a single symmetric flip rate $\eta$ governs the noise on the labels.
In our case however, the noise rate is not given, neither do we have any distributional assumptions other than requiring that the prevalence (rate of the minority/positive class) is strictly positive.
In other words, we do not claim that estimating the noise rate is new.
What we provide is an explicit number of examples that is enough for isolating $\eta$ within an interval of prescribed length, and we show how such an interval can be used, first for estimating the prevalence, and then for learning a hypothesis that has high recall and high precision with respect to the clean labels.
%
We also note that our results bound the number of examples and the number of ERM computations that are needed.
Whether the resulting algorithms are computationally efficient depends on whether ERM can be performed efficiently for the hypothesis space \Hh that is used.

\paragraph{Organization.}
Section~\ref{sec:preliminaries}
has preliminaries.
Section~\ref{sec:background} provides background knowledge for the random classification noise framework.
In Section~\ref{sec:framework} we introduce formally the PAC learning framework that focuses on high recall and high precision when the training examples are contaminated by random classification noise.
In Section~\ref{sec:characterization} we characterize precision and recall as a function of quantities in the confusion matrix that are computed in the no-noise distribution.
In Section~\ref{sec:isolation} we give a method for isolating the noise rate that provides both a lower bound and an upper bound.
In Section~\ref{sec:prevalence} we estimate a lower bound on the true (no-noise) prevalence $p$ by calculating appropriate quantities that also involve noise isolation with the technique developed in Section~\ref{sec:isolation}.
In Section~\ref{sec:learning} we combine our results so that we can give the sample complexity of ERM PAC learning that also achieves high recall and high precision guarantees.
Section~\ref{sec:discussion} discusses related settings and limitations.
Appendix~\ref{sec:appendix:background} 
contains the proofs of the results presented in Section~\ref{sec:background}; these are known results and techniques for traditional PAC learning under random classification noise.
Appendix~\ref{sec:appendix:subdivision} gives a subdivision variant of noise isolation that we developed initially and allows refinement of arbitrary intervals that isolate noise; however, this method performs more ERM computations and uses slightly larger sample size and for this reason we put it in the appendix.
Appendix~\ref{sec:appendix:finite}  gives the corresponding statements and proofs for finite hypothesis spaces using the same tools and techniques.

\section{Preliminaries}\label{sec:preliminaries}
In this section we discuss notation, the noise model, performance metrics, and some basic tools that we use in order to prove convergence.

\paragraph{Notation.}
%
We use $\charfunc{\cdot}$ for an indicator function.
For a random variable $X$ we denote its expected value with $\expected{X}$.
For easier reading 
we write $\naturalexp{z}$ to denote $e^z$.
We use $\ln(z)$ to denote the natural logarithm of $z$, while $\lg(z)$ is the logarithm of $z$ in base 2.
We use 
the definition for the conditional probability of two events; i.e., 
if $\mathcal{A}$ and $\mathcal{B}$ are two probability events such that $\prob{\mathcal{B}} > 0$, 
then 
$\prob{\mathcal{A} \mid \mathcal{B}} =
\prob{\mathcal{A} \cap \mathcal{B}}/\prob{\mathcal{B}}$.
We use \XX to denote the \emph{instance space}, \YY to denote the \emph{label space},  $\Cc \subseteq 2^{\XX}$ for the \emph{concept class}, and $\Hh\subseteq 2^{\XX}$ for the \emph{hypothesis space}. 
We assume reasonable representations of \Hh and \Cc that allow efficient evaluation of the functions on the various inputs.  The size of the representation is denoted as $\mathrm{size}(f)$ for some function $f\in\Hh$ or $f\in\Cc$.
An \emph{example} $(x, y)$ is a labeled instance.
We denote with \negex (resp.,~\posex) the label of negative (resp.,~positive) examples. 

The notation $\OOs{\cdot}$ suppresses factors that are polylogarithmic in the parameters of the problem, namely in $\nicefrac{1}{\delta}$, $\nicefrac{1}{\varepsilon}$, $\nicefrac{1}{\gamma}$, $\nicefrac{1}{\vartheta}$, $\nicefrac{1}{\xi}$, $\nicefrac{1}{p}$, and $\nicefrac{1}{(1-2\eta)}$; it does not suppress the dependence on the size $\abs{\Hh}$ or on the VC dimension $d$ of the hypothesis space.
Here $\delta$ is the failure probability, $p$ is the prevalence (rate of the minority class), and $\eta < 1/2$ is the noise rate.

\paragraph{Hypothesis Spaces.}
Our results hold for two kinds of hypothesis spaces: finite ones, and (possibly infinite) ones of finite VC dimension.
For a fixed set $\sample$ of $m$ instances $x_1,\ldots,x_m\in\XX$ we denote the set of all the \emph{behaviors} or \emph{dichotomies} on \sample that are induced or realized by the hypothesis space \Hh as $\Pi_\Hh(\sample)=\{(h(x_1),\ldots,h(x_m)) : h\in\Hh\}$.
The \emph{growth function} of \Hh is $\growth{m}=\max_{\sample\in\XX^m}\abs{\Pi_\Hh(\sample)}$. 
In other words, the growth function counts the maximum number of labelings that can be assigned by hypotheses in \Hh to any possible sample of size $m$.
The \emph{Vapnik-Chervonenkis (VC) dimension} of \Hh is the largest $d$ such that $\growth{d}=2^d$~\citep{PAC:VC-dimension}.

\subsection{Labels, Oracles, and Random Classification Noise}\label{sec:oracles}
An unknown but fixed distribution \DD will govern \XX.  We indicate that we are sampling an instance $x$ from \XX in accordance to some distribution \DD with $x\sim\DD$.
A label is assigned to such an instance by some ground truth function $c\in\Cc$, thus formulating an example $(x, y)$.  As we will be dealing with noise it is convenient to introduce the use of \emph{oracles} that return such labeled instances and we will denote such an oracle as \oracle to capture the dependence on the ground truth $c$ and underlying distribution \DD.

In situations where our data are corrupted by noise, we can talk about \emph{faulty} oracles. In particular, when an oracle is ``suffering'' from random classification noise~\citep{Noise:Misclassification} with noise rate $\eta < 1/2$, the following happens.
Upon request of an example by the learner from the examples oracle, 
the oracle samples an $x\sim\DD$ and returns: 
\begin{equation}\label{eq:RCNmodel}
\left\{
\begin{array}{rl}
    (x, c(x)), & \mbox{with probability $1 - \eta$}, \\
    (x, 1 - c(x)), & \mbox{with probability $\eta$}.
\end{array}
\right.
\end{equation}
In other words, such a faulty oracle will flip the label of an example with probability $\eta$.
Such a faulty oracle that suffers from random classification noise with noise rate $\eta$
is denoted as \rcnoracle.
It is often convenient to think that an example $(x, y')$ returned by \rcnoracle is obtained by first drawing an example $(x, y)$ from \oracle and then $y'$ is obtained from $y$ by following the rule (\ref{eq:RCNmodel}).

\smallskip

With $(x, y)\sim O$ we denote an example sampled from an oracle $O$, which may be faulty or not.

\subsection{Performance Metrics}
Given access to an examples oracle $O$, we use the following performance metrics.

With $\arisk{O}{h} = \expectedsub{(x, y)\sim O}{\charfunc{h(x)\neq y}}$ we denote 
the \emph{risk} of a hypothesis $h$.
In the case where the learner does not receive clean data (i.e., the oracle $O$ is faulty), this risk is the \emph{disagreement rate} of $h$ with the data-generating process.  Therefore this is a measure of compatibility of $h$ with the data-generating process, but does not reflect the compatibility of $h$ with the true ground truth function that we want to learn.
For a sequence of examples $\mathcal{S} = \seq{(x_1, y_1), \ldots, (x_m, y_m)}$, the \emph{empirical risk} (or, \emph{empirical disagreement rate}) of a hypothesis $h$ is denoted as
$\aemprisk{\sample}{h} = \frac{1}{m}\sum_{i=1}^m \charfunc{h(x_i) \neq y_i}$.
For a sample $\sample$ of $m$ examples, $\aemprisk{\sample}{h}$ takes values in $\{0,1/m,\ldots,1\}$; hence $\min_{h\in\Hh}\aemprisk{\sample}{h}$ is attained for every hypothesis space $\Hh$, finite or infinite, and we write $\arg\min_{h\in\Hh}\aemprisk{\sample}{h}$ for an arbitrary hypothesis that attains it.

Assuming that $\probsub{(x, y)\sim O}{y = \posex} > 0$, 
the \emph{recall} of a hypothesis $h$ is defined as 
$\arecall{O}{h} = \probsub{(x, y)\sim O}{h(x) = \posex \mid y = \posex}$.
Assuming that $\probsub{(x, y)\sim O}{h(x) = \posex} > 0$, 
the \emph{precision} of a hypothesis $h$ is defined as 
$\aprecision{O}{h} = \probsub{(x, y)\sim O}{y = \posex \mid h(x) = \posex}$. 

\subsection{Concentration and Uniform Convergence}\label{sec:preliminaries:tools}
\begin{proposition}[Hoeffding's inequality; \citealp{Basics:Hoeffding}]\label{prop:Hoeffding}
Let $\sample = (X_{1},\cdots, X_{k})$ be a sequence of $k$ independent random variables over a distribution $\DD$ such that $X_{i}\in [\alpha,\beta]$ for all $i=1,\cdots, k$. Let 
$\bar{X}_{k}:=\frac{1}{k}\sum_{i=1}^{k}X_{i}$. For any $\varepsilon>0$, we have
$\probsub{\sample\sim\DD^k}{\abs{\bar{X}_{k}-\expected{\bar{X}_{k}}}\geq \varepsilon}\leq 2\naturalexp{\frac{{-2k\varepsilon^{2}}}{(\beta-\alpha)^{2}}}$. 
\end{proposition}


\begin{lemma}[Sauer's lemma; \citealp{Basics:Sauer}]\label{lem:sauer}
For any hypothesis space \Hh with finite VC dimension $d \ge 1$ and $m$ examples,
it holds
$\growth{m} \le \sum_{i=0}^d \binom{m}{i}$. 
\end{lemma}
\begin{proposition}
\label{prop:sauer-useful}
Let $0 < d/m < 1$. Then,
$\sum_{i=0}^d \binom{m}{i} \le \left(\frac{em}{d}\right)^d.$
\end{proposition}
Proposition~\ref{prop:sauer-useful} is typically applied directly to Sauer's lemma (Lemma~\ref{lem:sauer}) and for this reason when Sauer's lemma is used into proofs, we use directly the inequality 
$\growth{m}\le(em/d)^d$ as this allows us to solve for $m$ and calculate a sample complexity bound.

For infinite \Hh we make the standard assumptions as by~\citet{PAC:Four-Germans}.
%
We use the classical uniform deviation inequality of Vapnik and Chervonenkis.
Note that in the proposition below the distribution $P$ governs $\XX\times\YY$ rather than $\XX$ as it was discussed in Section~\ref{sec:oracles}. This change also transfers slightly in the notation of the disagreement rate.

\begin{proposition}[Uniform convergence; \citealp{PAC:VC-dimension}; see {\citealp[Theorem~4.3]{Book:AnthonyBartlett}}]\label{prop:vc}
Let $P$ be any distribution over $\XX\times\{0,1\}$, let $S\sim P^m$, and let $\arisk{P}{h}=\probsub{(x,y)\sim P}{h(x)\neq y}$.
For every $\uptau\in(0,1)$,
$\probsub{S}{\sup_{h\in\Hh}\abs{\aemprisk{S}{h}-\arisk{P}{h}}\geq\uptau}\leq 4\,\growth{2m}\,e^{-m\uptau^2/8}$.
\end{proposition}

\paragraph{The Uniform Convergence Sample Size.}
In the main part of the paper the hypothesis space \Hh has finite VC dimension $d\ge 1$; the corresponding statements and proofs for finite hypothesis spaces are given in Appendix~\ref{sec:appendix:finite}.
We use the \emph{complexity term}
\begin{equation}\label{eq:comp}
\comp{x} := d\ln\left(\nicefrac{32}{x}\right)
\end{equation}
for $x\in(0,1]$.
Note that $\comp{x}$ is non-increasing in $x$ and moreover because $x\in(0, 1]$ we have that $\comp{x} \ge d\ln(32)$. Therefore, for every $c\ge 1$, $\comp{x/c} = d\ln(32c/x) = \comp{x} + d\ln(c) \le \comp{x} + \ln(c)\cdot\frac{\comp{x}}{\ln(32)} =\left(1+\log_{32}(c)\right)\comp{x}$, and hence constant factors in the argument only affect constants.
For $\uptau,\delta\in(0,1)$ we define the \emph{uniform convergence sample size}
\begin{equation}\label{eq:muc}
\muc{\uptau}{\delta} := \left\lceil\frac{16}{\uptau^2}\left(d\ln\frac{32}{\uptau^2}+\ln\frac{4}{\delta}\right)\right\rceil
= \left\lceil\frac{16}{\uptau^2}\left(\comp{\uptau^2}+\ln\frac{4}{\delta}\right)\right\rceil.
\end{equation}
%
%
In particular, $\muc{\uptau}{\delta}\le 1+\frac{16}{\uptau^2}\left(\comp{\uptau^2}+\ln\frac{4}{\delta}\right)$.
The term $\comp{x}$ is the only place where the hypothesis space enters the sample sizes of this paper.
In the statements and proofs that follow we do not use this notation and write $d\ln\frac{32}{x}$ explicitly as we believe this is a more natural choice for a computational learning theory paper.
For a finite hypothesis space, essentially all the results hold with $\ln\abs{\Hh}$ in the place of this term; the precise statements are given in Appendix~\ref{sec:appendix:finite}.

\paragraph{Asymptotic Forms.}
In the statements that follow we give explicit bounds on the number of examples and then we also give their asymptotic form.
Passing from the former to the latter always relies on the same two observations and for this reason we state them once here.
First, by the property of $\comp{\cdot}$ that we showed above, for a constant $a\ge 32$ and for $x\in(0,1]$ we have
$d\ln\frac{a}{x}\le\log_{32}(a)\cdot d\ln\frac{32}{x}$;
for example, $d\ln\frac{2^{13}}{x}\le\frac{13}{5}\,d\ln\frac{32}{x}$.
Second, for $x\in(0,1]$ we have $d\ln\frac{32}{x^2}\le 5\,d\ln\frac{2}{x}$, because $32=2^5$ and $1/x^2\le 1/x^5$.

Furthermore, the following lemma is also useful for the sample complexity calculations.
\begin{lemma}\label{lem:upper-bound-ln}
For any $x > 0$ and $c > 0$, it holds $\ln x \le \left(\ln\left(\frac{1}{c}\right) - 1\right) + c\cdot x$.
\end{lemma}
\begin{proof}
Let $f(x) = c\cdot x - \ln x + \ln\left(\frac{1}{c}\right) - 1$, with $x > 0$.
Then, $f'(x) = c - 1/x$. Furthermore, $f'(x) \ge 0 \Rightarrow x \ge 1/c$.
Also, $f\left(1/c\right) = 1 - \ln\left(1/c\right) + \ln\left(1/c\right) - 1 = 0$.
Hence, $f(x) \ge 0$ for any $x > 0$.
\end{proof}

\begin{restatable}[Uniform convergence sample size]{lemma}{lemuc}\label{lem:uc}
Let $P$ be any distribution over $\XX\times\{0,1\}$ and let $\uptau,\delta\in(0,1)$.
If $m\ge\muc{\uptau}{\delta}$ and $S\sim P^m$, then with probability at least $1-\delta$ we have
$\abs{\aemprisk{S}{h}-\arisk{P}{h}}<\uptau$ for all $h\in\Hh$ simultaneously.
\end{restatable}

\ifproofsinline
\begin{proof}
Since $\uptau<1$ and $d\geq 1$  for the sample size $m$ it holds that 
$m\geq\muc{\uptau}{\delta}\geq 16d\ln 32>d$. Hence, Sauer's lemma (Lemma~\ref{lem:sauer}) together with Proposition~\ref{prop:sauer-useful} gives
$\growth{2m}\leq(2em/d)^d$.  By Proposition~\ref{prop:vc} it is therefore
enough to show that
\begin{equation}\label{eq:vcuc-goal}
4\left(\frac{2em}{d}\right)^de^{-m\uptau^2/8}\leq\delta\,.
\end{equation}
Hence, if we take the logarithm of the left-hand side of (\ref{eq:vcuc-goal}) we have
\begin{equation}\label{eq:vcuc-goal-intermediate}
\ln4 + d\ln\left(\frac{2em}{d}\right) - m\uptau^2/8 
= 
\ln 4 + 
d\ln m + d\ln\left(\frac{2e}{d}\right) - m\uptau^2/8\,.
\end{equation}
By Lemma~\ref{lem:upper-bound-ln}
with $x=m$ and $c=\uptau^2/(16d)$ we have 
$\ln m \le \ln(16d/\uptau^2) - 1 + \frac{\uptau^2}{16d}m$ and therefore 
we can upper bound (\ref{eq:vcuc-goal-intermediate}) by 
\begin{displaymath}
\ln 4 
+ 
d\left(\ln(16d/\uptau^2) - 1 + \frac{\uptau^2}{16d}m\right) + d\ln\left(\frac{2e}{d}\right) - m\uptau^2/8
= 
\ln 4
-
\frac{\uptau^2}{16}m
+
d\ln(16d/\uptau^2) - d + d\ln\left(\frac{2e}{d}\right)
\,.
\end{displaymath}
Hence the logarithm of the left-hand side of (\ref{eq:vcuc-goal}) is at most
\begin{displaymath}
\ln 4
-\frac{\uptau^2}{16}m
+
d \left(\ln\frac{32}{\uptau^2}\right)\,.
\end{displaymath}
This last quantity is at most
$\ln\delta$ whenever
$m\geq\frac{16}{\uptau^2}\left(d\ln\frac{32}{\uptau^2}+\ln\frac{4}{\delta}\right)$.
Now, Proposition~\ref{prop:vc} bounds the probability that the supremum is at least
$\uptau$, so on the complement the supremum is strictly less than $\uptau$.
\end{proof}

\fi

We call a sample $S$ that satisfies the conclusion of Lemma~\ref{lem:uc} \emph{uniformly $\uptau$-good}.
Lemma~\ref{lem:uc} makes no assumption on $P$; in particular it applies to the distribution of the examples that \rcnoracle returns.

\section{Background on Random Classification Noise}\label{sec:background}
Below we discuss some important background from the RCN model~\citep{Noise:Misclassification,Book:Noise}; a detailed exposition for finite classes appears in~\citet{Noise:Chapter:Fundamentals}.
The results using hypothesis spaces that have finite-VC dimension are obtained by replacing a finite union bound with uniform convergence, as already noted by~\citet{Noise:Misclassification}.
The results presented in this section are known but for completeness and self-containment purposes we also include their proofs in  Appendix~\ref{sec:appendix:background}.

\begin{fact}[Ordering of hypotheses under RCN;~\citealp{Noise:Misclassification}]\label{fact:RCN-hypotheses-ordering}
For every hypothesis $h$, the disagreement rate of $h$ with the noisy examples and its clean error are related by
\begin{displaymath}
\arisk{\rcnoracle}{h} = \eta + (1-2\eta)\,\arisk{\oracle}{h}\,.
\end{displaymath}
\end{fact}

Indeed, the noisy label disagrees with $h(x)$ with probability $\eta$ when $h(x)=c(x)$ and with probability $1-\eta$ when $h(x)\neq c(x)$.
Hence, when $c\in\Hh$, the smallest disagreement rate over \Hh equals $\eta$, it is attained by $c$, and every hypothesis that attains it agrees with $c$ except on a set of probability zero under \DD.
Combining this identity with uniform convergence gives the following lemma.

\begin{restatable}[Minimizing disagreements on a uniformly good sample]{lemma}{lemgood}\label{lem:good}
Let $c\in\Cc\subseteq\Hh$ and let $S$ be a sample from \rcnoracle that is uniformly $\uptau$-good. Then:
\begin{enumerate}
\item[(a)] $\abs{\min_{h\in\Hh}\aemprisk{S}{h}-\eta}<\uptau$;
\item[(b)] every minimizer $h_S$ of $\aemprisk{S}{\cdot}$ over \Hh satisfies $\arisk{\oracle}{h_S}<2\uptau/(1-2\eta)$.
\end{enumerate}
\end{restatable}

\paragraph{An Upper Bound on the Noise Rate.}
Algorithm~\ref{algo:noise:upperbound} is the guess-and-verify procedure of~\citet{Noise:Misclassification} (see also~\citealp{Book:Noise}) for computing an upper bound $\eta_b<1/2$ on the noise rate $\eta$: the candidate bound approaches $1/2$ geometrically by dividing in half the distance between $1/2$ and the previous guess for an upper bound on the noise rate. The procedure halts as soon as the smallest empirical disagreement rate is clearly below the latest candidate for the upper bound on the noise rate.

\begin{algorithm}[t]\caption{Upper bound $\eta_b$ on the random classification noise rate $\eta$~\citep{Noise:Misclassification}}\label{algo:noise:upperbound}
Initialize $\hat{\eta}_b \assign 1/4$ and $r
\assign 1$;

\Repeat{the halt condition is satisfied}{
    Draw a sample $\sample_r$ of $m_r = \muc{2^{-(r+2)}}{\delta 2^{-r}}$ examples from \rcnoracle;\label{algo:noise:upperbound:sample}

    $\hat{R}_{\min} \assign \min_{h\in\Hh }\aemprisk{\sample_r}{h}$ \tcp*{ERM computation}

    \lIf{$\hat{R}_{\min} < \hat{\eta}_b - 2^{-(r+2)}$}{
        halt and output $\hat{\eta}_b$
    }
    \lElse{
        $r \assign r + 1$
        and
        $\hat{\eta}_b \assign 1/2 - 2^{-(r+1)}$
    }
}
\end{algorithm}

The sample size $\muc{2^{-(r+2)}}{\delta 2^{-r}}$ of round $r$ is given by (\ref{eq:muc}); for finite \Hh the corresponding sample size $\left\lceil 2^{2r+3}\ln\left(\abs{\Hh}2^{r+1}/\delta\right)\right\rceil$ is, up to the constant inside the logarithm, the one of~\citet{Noise:Misclassification} (Appendix~\ref{sec:appendix:finite}).

\begin{restatable}[Upper bound on noise; finite VC-dimension version of ~\citealp{Noise:Misclassification}]{theorem}{thmvcal}\label{thm:upper-al:iterations-and-sample-size}
Let $\Cc\subseteq\Hh$, where \Hh has finite VC dimension $d\ge 1$, and let $\eta\in[0,1/2)$ be the noise rate.
With probability at least $1-\delta$, Algorithm~\ref{algo:noise:upperbound} halts within $r^\star := 1 + \left\lceil \lg\left(1 - 2\eta\right)^{-1}\right\rceil$ rounds, the value $\eta_b$ that it returns satisfies $\eta<\eta_b<1/2$, and the total number of examples is less than
\begin{displaymath}
r^\star+\frac{2^{14}}{3(1-2\eta)^{2}}\left(d\ln\frac{2^{13}}{(1-2\eta)^2}+\ln\frac{16}{\delta(1-2\eta)}\right),
\end{displaymath}
which is $\OO{\frac{1}{(1-2\eta)^{2}}\left(d\ln\frac{2}{1-2\eta}+\ln\frac{1}{\delta}\right)}$.
\end{restatable}

The returned bound is not much closer to $1/2$ than the noise rate itself; this is implicit in the analysis of~\citet{Noise:Misclassification} and is stated explicitly by~\citet{Noise:Chapter:Fundamentals}; we use it repeatedly.

\begin{restatable}{corollary}{corupperalineq}\label{cor:upper-al:ineq}
On the event of Theorem~\ref{thm:upper-al:iterations-and-sample-size}, which has probability at least $1-\delta$, the upper bound $\eta_b$ returned by Algorithm~\ref{algo:noise:upperbound} satisfies
$1-2\eta_{b} \geq \frac{1}{4} \left(1-2\eta\right)$.
\end{restatable}

\paragraph{Minimizing Disagreements.}
The following theorem gives a sufficient sample size for PAC learning under random classification noise by empirical risk minimization, when an upper bound on the noise rate is available.

\begin{theorem}[Finite \Hh, minimizing disagreements under RCN;~\citealp{Noise:Misclassification}]\label{PACwnoise}
Let \Hh be a finite hypothesis space with $\Cc\subseteq\Hh$, and let $0 \le \eta \le \eta_b < 1/2$.
If
$m\geq 2\varepsilon^{-2}(1-2\eta_{b})^{-2}\ln\left(2\abs{\Hh}/\delta\right)$,
then, with probability at least $1-\delta$ over a sequence $\sigma$ of $m$ examples from \rcnoracle, every $h\in\Hh$ that minimizes the number of disagreements with $\sigma$ satisfies $\arisk{\oracle}{h} < \varepsilon$.
\end{theorem}

Lemmas~\ref{lem:uc} and~\ref{lem:good} give the same clean-risk guarantee for hypothesis spaces that have finite VC-dimension using the sample size in~(\ref{eq:muc}).

\begin{restatable}[\Hh with finite VC-dimension, minimizing disagreements under RCN]{corollary}{corermuc}\label{cor:erm-uc}
Let $\Cc\subseteq\Hh$, where \Hh has finite VC dimension $d\ge 1$, let $0\le\eta\le\eta_b<1/2$, and let $\varepsilon,\delta\in(0,1)$.
With probability at least $1-\delta$ over a sample \sample of
\begin{displaymath}
\muc{\varepsilon(1-2\eta_b)/2}{\delta}=\left\lceil\frac{64}{\varepsilon^2(1-2\eta_b)^2}\left(d\ln\frac{128}{\varepsilon^2(1-2\eta_b)^2}+\ln\frac{4}{\delta}\right)\right\rceil
\end{displaymath}
examples from \rcnoracle, every $h_\sample\in\Hh$ that minimizes disagreements with $\sample$ satisfies $\arisk{\oracle}{h_\sample}<\varepsilon$.
\end{restatable}

Corollary~\ref{cor:upper-al:ineq} ensures that using the bound $\eta_b$ computed by Algorithm~\ref{algo:noise:upperbound} changes this sample size by at most a constant factor relative to using $\eta$.
Put it differently, applying Corollary~\ref{cor:upper-al:ineq} to Corollary~\ref{cor:erm-uc}, allows the bound on the number of examples to depend asymptotically to the quantity $(1-2\eta)^{-2}$, even though the noise rate $\eta$ is unknown -- similar to the sample complexity bound of Theorem~\ref{thm:upper-al:iterations-and-sample-size}.

\section{The Learning Framework}\label{sec:framework}
We adapt the definition of PAC learning with high recall and high precision of~\citet[Definition~3.3]{Imbalanced:DiochnosTrafalis} to learning from noisy examples.
We are interested in predicting rare events, and by convention the rare class is the positive class.
\begin{definition}[Prevalence]
For a target $c$ and a distribution \DD over \XX, the \emph{prevalence (rate of the minority class)} is $p=\probsub{(x,y)\sim\oracle}{y=\posex}=\probsub{x\sim\DD}{c(x)=\posex}$.    
\end{definition}
Furthermore, so that the rare class is actually rare, we consider distributions with $0<p<1/2$.

\begin{definition}[PAC imbalanced learning under random classification noise]\label{def:PACIRCN}
A concept class \Cc is \emph{PAC imbalanced-learnable} by a hypothesis space \Hh in the presence of random classification noise if there exist a learning algorithm \algo and a polynomial $m(\cdot,\cdot,\cdot,\cdot,\cdot,\cdot,\cdot,\cdot)$ with the following property.
For every $c\in\Cc$, every distribution \DD over \XX under which the prevalence $p$ of $c$ satisfies $0<p<1/2$, every noise rate $\eta\in[0,1/2)$, and every $\varepsilon,\delta,\gamma,\vartheta\in(0,1)$, if \algo is given the inputs $\varepsilon$, $\delta$, $\gamma$, $\vartheta$, and access to the oracle \rcnoracle, then, with probability at least $1-\delta$ over the examples and the internal randomness of \algo, the following hold simultaneously:
\begin{enumerate}
\item[(i)] \algo draws at most $m\left(\nicefrac{1}{\varepsilon},\nicefrac{1}{\delta},\nicefrac{1}{\gamma},\nicefrac{1}{\vartheta},\nicefrac{1}{p},\nicefrac{1}{(1-2\eta)},n,\mathrm{size}(c)\right)$ examples from \rcnoracle and halts, where $n$ is the dimension of the instances and $\mathrm{size}(c)$ is the size of the representation of $c$;
\item[(ii)] its output $h\in\Hh$ satisfies 
\begin{displaymath}
\left\{
\begin{array}{rcl}
\arisk{\oracle}{h} &\le & \varepsilon  \\
\arecall{\oracle}{h} &\ge & 1-\gamma \\
\aprecision{\oracle}{h} &\ge & 1-\vartheta
\end{array}
\right.
\end{displaymath}
\end{enumerate}
If, in addition, the running time of \algo on this event is polynomial in the same quantities, then \algo is an \emph{efficient} PAC imbalanced-learning algorithm in the presence of random classification noise.
\end{definition}

The learner receives neither $p$ nor $\eta$, but its sample bound may depend on both.
Because sampling is adaptive, termination, the sample bound, and correctness are guaranteed on the same event of probability at least $1-\delta$.
If an upper bound $\eta_b<1/2$ is supplied, one may instead allow dependence on $1/(1-2\eta_b)$; Algorithm~\ref{algo:main} obtains such a bound itself.
Throughout we assume $\Cc\subseteq\Hh$.
In the main part of the paper $\Hh$ has finite VC dimension $d$; Appendix~\ref{sec:appendix:finite} treats finite $\Hh$.
Our sample bounds are polynomial in $d$, or in $\ln\abs{\Hh}$ for finite $\Hh$; hence they satisfy requirement~(i) of Definition~\ref{def:PACIRCN} whenever $d$, respectively $\ln\abs{\Hh}$, is bounded by a polynomial in $n$ and $\mathrm{size}(c)$.
Section~\ref{sec:discussion:cohen} examines what fails without realizability.

\section{Recall and Precision Through the Clean Error Rate}\label{sec:characterization}

We refine the reduction of~\citet{Imbalanced:DiochnosTrafalis} from recall and precision to clean error, and state a converse for a fixed hypothesis.
A relation of this kind is due to~\citet[Theorem~1]{Imbalanced:JubaLe}: for a hypothesis with precision above $1/2$, the larger of the precision and recall losses is, up to a factor of~$3$, the error rate divided by the prevalence.
Lemma~\ref{lem:characterization} states it with separate tolerances $\gamma$ and $\vartheta$ for recall and precision and without the condition on the precision.

Throughout, for a hypothesis $h$ and a target $c$ with prevalence $p = \probsub{(x,y)\sim\oracle}{y=\posex}\in(0,1/2)$, all probabilities are over clean examples $(x,y)\sim\oracle$ unless stated otherwise, and we write
\begin{displaymath}
\left\{
\begin{array}{rcl}
\FN{h} &=& \probsub{\DD}{h(x)=\negex \wedge y=\posex},\\
\FP{h} &=& \probsub{\DD}{h(x)=\posex \wedge y=\negex},\\
\TP{h} &=& \probsub{\DD}{h(x)=\posex \wedge y=\posex}
\end{array}
\right.
\end{displaymath}
for the probabilities of a false negative, a false positive, and a true positive, so that 
\begin{equation}\label{eq:imp_obs}
\left\{
\begin{array}{rcl}
\arisk{\oracle}{h} &=& \FN{h}+\FP{h} \\
\TP{h} &=& p - \FN{h}
\end{array}
\right.
\end{equation}

\begin{lemma}[Characterization of high recall and high precision]\label{lem:characterization}
Let $\gamma,\vartheta\in(0,1)$ and let $h$ be a hypothesis with $\prob{h(x)=\posex}>0$. Then:
\begin{enumerate}
\item[(a)] $\arecall{\oracle}{h}\ge 1-\gamma$ if and only if $\FN{h}\le\gamma p$.
\item[(b)] $\aprecision{\oracle}{h}\ge 1-\vartheta$ if and only if $\FP{h}\le\frac{\vartheta}{1-\vartheta}\,\TP{h}$.
\item[(c)] (Sufficient condition.) If $\arisk{\oracle}{h}\le\min\{\gamma,\vartheta\}\,p$, then $\arecall{\oracle}{h}\ge 1-\gamma$ and $\aprecision{\oracle}{h}\ge 1-\vartheta$.
\item[(d)] (Converse.) If $\arecall{\oracle}{h}\ge 1-\gamma$ and $\aprecision{\oracle}{h}\ge 1-\vartheta$, then $\arisk{\oracle}{h}\le\left(\gamma+\frac{\vartheta}{1-\vartheta}\right)p$. For $\vartheta\le 1/2$ the right-hand side is at most $(\gamma+2\vartheta)p\le 3\max\{\gamma,\vartheta\}\,p$.
\end{enumerate}
\end{lemma}
\begin{proof}
(a) $\arecall{\oracle}{h} = \TP{h}/p = 1-\FN{h}/p$.

(b) $\aprecision{\oracle}{h} = \TP{h}/(\TP{h}+\FP{h})$, and $\TP{h}/(\TP{h}+\FP{h})\ge 1-\vartheta$ is equivalent to $\vartheta\,\TP{h}\ge(1-\vartheta)\FP{h}$.

(c) We have 
\begin{displaymath}
\FN{h}\le\arisk{\oracle}{h}\le\gamma p,    
\end{displaymath}
which gives the recall by~(a).

Moreover, 
\begin{displaymath}
(1-\vartheta)\FP{h}+\vartheta\,\FN{h}\le\FP{h}+\FN{h}=\arisk{\oracle}{h}\le\vartheta p.
\end{displaymath}
Moving $\vartheta\,\FN{h}$ to the right-hand side gives $(1-\vartheta)\FP{h}\le\vartheta\left(p-\FN{h}\right)=\vartheta\,\TP{h}$, which gives the precision by~(b).

(d) By~(a) and~(b), $\arisk{\oracle}{h}=\FN{h}+\FP{h}\le\gamma p+\frac{\vartheta}{1-\vartheta}\TP{h}\le\left(\gamma+\frac{\vartheta}{1-\vartheta}\right)p$, because $\TP{h}\le p$.
\end{proof}

Note that the condition $\prob{h(x)=\posex}>0$ is automatically satisfied when $\arisk{\oracle}{h} < p$. 
To see this, 
$\arisk{\oracle}{h} = \FN{h} + \FP{h} \ge \FN{h}$. 
However, 
$\arisk{\oracle}{h} < p
\Leftrightarrow 
\FN{h} + \FP{h} < p$
and therefore $\FN{h} < p$.
But this implies that 
$\TP{h}=p-\FN{h} > 0$,
or, in other words, 
$\prob{h(x)=\posex} > 0$.

The sufficient and converse tolerances are within a constant factor when $\gamma$ and $\vartheta$ are comparable; they can differ substantially otherwise.
For learning, a certified lower bound on the unknown prevalence suffices:

\begin{corollary}[Learning with a lower bound on the prevalence]\label{cor:characterization:pb}
Let $0<p_b\le p$ and let $h$ be a hypothesis with $\arisk{\oracle}{h}<\min\{\varepsilon,\gamma p_b,\vartheta p_b\}$.
Then 
\begin{displaymath}
\left\{
\begin{array}{rcl}
\arisk{\oracle}{h} &<& \varepsilon,\\
\arecall{\oracle}{h} &>& 1-\gamma,\\
\aprecision{\oracle}{h} &>& 1-\vartheta.
\end{array}
\right.
\end{displaymath}
\end{corollary}
\begin{proof}
We have
$\arisk{\oracle}{h}
<
\min\{\varepsilon,\gamma p_b,\vartheta p_b\}$.
One implication here is that
$\arisk{\oracle}{h} < \varepsilon$.

A different implication is that because $\min\{\varepsilon,\gamma p_b,\vartheta p_b\} 
\le 
\min\{\gamma p_b,\vartheta p_b\}$
we have that 
$\arisk{\oracle}{h}
<
\min\{\gamma p_b,\vartheta p_b\}
= p_b\min\{\gamma, \vartheta\}
\le p\min\{\gamma, \vartheta\}$.

One can use this last condition as the premise of Lemma~\ref{lem:characterization}(c) and this would give non-strict inequalities for recall and precision. However, we can have strict inequalities with a simple argument. Choose $t$ such that
$\arisk{\oracle}{h}/p < t < \min\{\gamma,\vartheta\}$.
Applying Lemma~\ref{lem:characterization}(c) with both tolerances
equal to $t$, we obtain recall and precision at least $1-t$,
which is strictly greater than both $1-\gamma$ and $1-\vartheta$.
\end{proof}

A bound $p_b$ within a constant factor of $p$ therefore loses only a constant factor in the target accuracy.
Section~\ref{sec:prevalence} obtains such a bound from noisy examples.

\paragraph{Comparison with the Earlier Precision Bound.}
\citet[Theorem~3.1]{Imbalanced:DiochnosTrafalis} use the tolerance $\min\{\varepsilon,\gamma p_b,\vartheta p_b/2\}$ for $\gamma\le 1/2$, based on a precision bound that depends on recall.
The issue is whether precision can instead be bounded directly in terms of the clean error and prevalence, without a recall-dependent factor or the restriction $\gamma\le 1/2$, so that the guarantee applies for every $\gamma\in(0,1)$.

First of all, note that the trivial classifier that always predicts the negative (majority) class has risk exactly $p$.  Hence a non-trivial classifier should satisfy $\arisk{\oracle}{h}<p$.
Suppose that $\arisk{\oracle}{h}\le\vartheta p$ for some $\vartheta\in(0,1)$.
Then $\FN{h}\le\arisk{\oracle}{h}<p$, so $\TP{h}=p-\FN{h}>0$. 
Moreover, by (\ref{eq:imp_obs}) we have that 
\begin{displaymath}
\FP{h}=\arisk{\oracle}{h}-\FN{h}\le\vartheta p-\FN{h}\le\vartheta p-\vartheta\,\FN{h}=\vartheta\,\TP{h}\,.
\end{displaymath}
Therefore, for $\vartheta\in(0, 1)$ we have, 
\begin{displaymath}
\aprecision{\oracle}{h}=\frac{\TP{h}}{\TP{h}+\FP{h}}\ge\frac{\TP{h}}{\TP{h}+\vartheta\,\TP{h}}=\frac{1}{1+\vartheta}
= \frac{1-\vartheta}{1-\vartheta^2}
>
1-\vartheta\,.
\end{displaymath}
This argument uses neither $\gamma$ nor the recall of $h$: the bound on the risk alone forces $\TP{h}\ge(1-\vartheta)p > 0$.
Hence the tolerance $\min\{\gamma,\vartheta\}\,p$ suffices for all $\gamma,\vartheta\in(0,1)$, without a recall-dependent precision bound or the factor $1/2$.

\section{Isolating the Noise Rate}\label{sec:isolation}

Algorithm~\ref{algo:noise:upperbound} gives an upper bound on $\eta$.
To isolate $\eta$ within an interval of length $\xi$, Algorithm~\ref{algo:noise:bounded:direct} instead draws a uniformly $(\xi/2)$-good sample and places an interval of radius $\xi/2$ around the smallest empirical disagreement rate.
Lemma~\ref{lem:good}(a) ensures that the true noise rate will be within the interval returned.  Furthermore, clipping to $[0,1/2]$ respects the permissible range for the noise rate.
\label{sec:results:noise-isolation:direct}

\begin{algorithm}[ht]
\caption{Isolating the Noise Rate $\eta$ Using a Single Sample}\label{algo:noise:bounded:direct}
\KwIn{\rcnoracle, maximum interval length $\xi$, failure probability $\delta$.}
\KwOut{Interval $\mathcal{I}\subseteq[0, 1/2]$ of length at most $\xi$}
$S \assign$ Draw $m = \muc{\xi/2}{\delta}$ examples from \rcnoracle\;\label{algo:noise:bounded:direct:sample}
$h^\star \assign \argmin_{h\in\Hh} \aemprisk{S}{h}$\;
$r \assign \aemprisk{S}{h^\star}$\;
$\ell \assign \max\{0, r - \xi/2\}$;
$u \assign \min\{1/2, r + \xi/2\}$ \tcp*{Keep $\mathcal{I}$ inside $[0, 1/2]$}
\Return $[\ell, u]$;
\end{algorithm}

\begin{restatable}[Isolating the noise rate with a single sample]{lemma}{lemisolatenoisedirect}\label{lem:samples:algorithm:noise-isolation:direct}
Let $\Cc\subseteq\Hh$, where \Hh has finite VC dimension $d\ge 1$, and let $\xi,\delta\in(0,1)$.
With probability at least $1-\delta$, Algorithm~\ref{algo:noise:bounded:direct} returns an interval $\mathcal{I}\subseteq[0, 1/2]$ of length at most $\xi$ that contains the noise rate $\eta$.
The algorithm performs a single ERM computation and uses
\begin{displaymath}
\muc{\xi/2}{\delta}=\left\lceil\frac{64}{\xi^2}\left(d\ln\frac{128}{\xi^2}+\ln\frac{4}{\delta}\right)\right\rceil
\end{displaymath}
examples, which is $\OO{\frac{1}{\xi^2}\left(d\ln\frac{2}{\xi}+\ln\frac{1}{\delta}\right)}$.
\end{restatable}

\ifproofsinline
\begin{proof}
By Lemma~\ref{lem:uc} and the choice of the sample size, the sample $S$ is uniformly $(\xi/2)$-good with probability at least $1-\delta$.
We condition on this.
By Lemma~\ref{lem:good}(a), the value $r=\aemprisk{S}{h^\star}=\min_{h\in\Hh}\aemprisk{S}{h}$ satisfies $\abs{r-\eta}<\xi/2$, that is, $r - \xi/2 < \eta < r + \xi/2$.
Since in addition $0 \le \eta < 1/2$, we obtain
$\ell = \max\{0, r - \xi/2\} \le \eta \le \min\{1/2, r + \xi/2\} = u$.
Finally, $u - \ell \le (r + \xi/2) - (r - \xi/2) = \xi$ and $[\ell, u]\subseteq[0, 1/2]$ by construction.
The number of examples is $\muc{\xi/2}{\delta}$, which is given by (\ref{eq:muc}) with $\uptau=\xi/2$.
The asymptotic form follows from the two observations on asymptotic forms in Section~\ref{sec:preliminaries:tools}.
\end{proof}

\fi

Appendix~\ref{sec:appendix:subdivision} gives a subdivision variant that produces nested intervals at a larger sampling and ERM cost.
Both procedures exploit Fact~\ref{fact:RCN-hypotheses-ordering} and estimate $\eta$ through the minimum empirical risk. Hence, both of these noise estimators require realizability; see  Section~\ref{sec:discussion:cohen} for related discussion.

\section{Estimating the Prevalence through the Noise Rate}\label{sec:prevalence}
We use noise isolation to estimate the prevalence from noisy examples.
The starting point is the relation between clean and noisy positive-label probabilities.

\subsection{The Prevalence under Random Classification Noise}\label{sec:noise-estimation:prevalence}

\begin{restatable}[Prevalence under RCN]{lemma}{lemminority}\label{lem:minority}
Let $p = \probsub{(x, y)\sim\oracle}{y = \posex}$ be the prevalence and let $p_{N} = \probsub{(x, y)\sim\rcnoracle}{y = \posex}$ be the prevalence of the noisy labels.
Then $p_N=\eta+(1-2\eta)p$, that is,
\begin{displaymath}
p = \frac{p_N-\eta}{1-2\eta}\,.
\end{displaymath}
\end{restatable}

\ifproofsinline
\begin{proof}
A noisy example is positive either because the clean example is positive and its label was not flipped, or because the clean example is negative and its label was flipped.
Hence $p_N = p(1-\eta) + (1-p)\eta = \eta + (1-2\eta)p$, and solving for $p$ gives the claim, since $\eta<1/2$.
\end{proof}

\fi

Thus $p$ is the ratio of the two quantities $\Delta:=p_N-\eta$ and $1-2\eta$, and both involve the noise rate.
The noisy prevalence $p_N$ itself is easy to estimate: it is the expected fraction of positive labels in a noisy sample.
To obtain a lower bound on the true prevalence $p$ we need a lower bound for the numerator $\Delta$ and an upper bound for the denominator $1-2\eta$.
Two user-chosen constants $\alpha,\beta\in(0,1)$ specify how tight these bounds the user would like them to be. 
All guarantees hold for every choice, and the reader may fix $\alpha=\beta=1/2$ throughout.
Suppose that we have computed
\begin{equation}\label{eq:beta-requirement}
\text{a number $\Delta_\ell$ with } \alpha\Delta\le\Delta_\ell\le\Delta
\qquad\text{and}\qquad
\text{a number $\eta_\ell\le\eta$ with } \frac{1-2\eta}{1-2\eta_\ell} \ge \beta\,.
\end{equation}
Then $p_b:=\Delta_\ell/(1-2\eta_\ell)$ satisfies
\begin{displaymath}
p=\frac{\Delta}{1-2\eta}\ \ge\ \frac{\Delta_\ell}{1-2\eta_\ell}=p_b\ \ge\ \frac{\alpha\Delta}{1-2\eta}\cdot\frac{1-2\eta}{1-2\eta_\ell}\ \ge\ \alpha\beta\,p\,.
\end{displaymath}
Sections~\ref{sec:results:upper-bound} and~\ref{sec:lower-bound:delta} compute $\eta_\ell$ and $\Delta_\ell$, respectively, and Section~\ref{sec:prevalence:estimate} combines them.

\subsection{An Upper Bound on \texorpdfstring{$1-2\eta$}{1 - 2 eta}}\label{sec:results:upper-bound}

A lower bound $\eta_\ell$ on the noise rate provides an upper bound on $1-2\eta$ and the requirement in (\ref{eq:beta-requirement}) asks that $\eta-\eta_\ell$ be small compared to the distance of $\eta$ from $1/2$.
The idea of our solution is the following.
First we calculate an upper bound $\eta_{u}^{(AL)}$ on the noise rate; e.g., by running Algorithm~\ref{algo:noise:upperbound}. Then we look at the ``gap'' between $\eta_{u}^{(AL)}$ and $1/2$ and we subdivide that region into $(1+\beta)/(1-\beta)$ parts. We now set $\uptau_{\max}$ to be the length of these subintervals and we require to isolate the noise rate $\eta$ within an interval $[\eta_{\ell}, \eta_u]$ of length $2\uptau_{\max}$. The final interval that we return for the noise isolation has upper bound the minimum between $\eta_{u}^{(AL)}$ and $\eta_u$ and more importantly, the lower endpoint is the maximum between 0 and $\eta_\ell$.
The lower endpoint $\eta_\ell$ of this interval is the lower bound that we need.
Algorithm~\ref{algo:upper-bound:denominator} has the details in pseudo-code.

\begin{algorithm}[ht]
\caption{Lower bound $\eta_\ell$ on the noise rate, for an upper bound on $1 - 2\eta$}\label{algo:upper-bound:denominator}
\KwIn{\rcnoracle, ratio $\beta\in(0,1)$, failure probability $\delta$}
\KwOut{$\eta_\ell$ and $\eta_u^{(AL)}$ such that $\eta_\ell\le\eta<\eta_u^{(AL)}$ and $(1-2\eta)/(1-2\eta_\ell) \ge \beta$.}
\SetKwFunction{IsolateLabelNoise}{IsolateNoise}
$\eta_u^{(AL)} \assign$ output of Algorithm~\ref{algo:noise:upperbound} with failure probability $\delta/2$\;
$\uptau_{\max} \assign \left(1/2-\eta_u^{(AL)}\right)\left(1-\beta\right)/\left(1+\beta\right)$\;
$[\eta_\ell, \eta_u] \assign $ \IsolateLabelNoise{$\rcnoracle, 2\uptau_{\max}, \delta/2$}
\tcp*{Algorithm~\ref{algo:noise:bounded:direct}}
\Return $\eta_{\ell}$ and $\eta_u^{(AL)}$;
\end{algorithm}

\begin{remark}
Note that providing the trivial solution $\eta_\ell = 0$ is actually meaningful whenever the required denominator ratio still holds, and in some cases it may indeed happen. For example, assume that $\beta = 1/2$ and $\eta = 0.05$. Running Algorithm~\ref{algo:noise:upperbound} would typically return $\eta_u^{(AL)} = 1/4$ and hence we would set $\tau_{\max} = 1/12$.  In other words, we want to isolate $\eta = 0.05$ within an interval of length $2\tau = 1/6 \approx 0.167$.  But such an isolating interval for such a noise rate will typically have the form $[0, u]$ for some $u\le 1/6$, and therefore $0$ would be the lower bound that we would return.
\end{remark}

\begin{restatable}[Correctness of Algorithm~\ref{algo:upper-bound:denominator}]{lemma}{lemalgocorrectnessdenominator}\label{CorAlgo4}
Let $\beta\in(0,1)$.
Suppose that the two subroutines of Algorithm~\ref{algo:upper-bound:denominator} succeed, that is, $\eta<\eta_u^{(AL)}<1/2$ and the interval $[\eta_\ell,\eta_u]\subseteq[0,1/2]$ contains $\eta$ and has length at most $2\uptau_{\max}$.
Then $0\le\eta_\ell\le\eta$ and
$\frac{1-2\eta}{1-2\eta_\ell} \ge \beta$.
\end{restatable}

\ifproofsinline
\begin{proof}
Recall that $\uptau_{\max}=\left(\frac12-\eta_u^{(AL)}\right)\frac{1-\beta}{1+\beta}$.
Since the interval $[\eta_\ell,\eta_u]\subseteq[0,1/2]$ contains $\eta$ and has length at most $2\uptau_{\max}$, we have $0\le\eta_\ell\le\eta$ and $\eta_\ell\ge\eta-2\uptau_{\max}$.
Therefore $1-2\eta_\ell\le 1-2\eta+4\uptau_{\max}$, and it suffices to show that
$1-2\eta\ge\beta\left(1-2\eta+4\uptau_{\max}\right)$, that is, that $4\beta\uptau_{\max}\le(1-\beta)(1-2\eta)$.
Indeed, using $2\beta\le 1+\beta$ and then $\eta < \eta_u^{(AL)}$ we obtain the desired inequality as shown below:
\begin{displaymath}
4\beta\uptau_{\max}=2\beta\left(1-2\eta_u^{(AL)}\right)\frac{1-\beta}{1+\beta}
\le\left(1-2\eta_u^{(AL)}\right)(1-\beta)<(1-2\eta)(1-\beta)\,.\qedhere
\end{displaymath}
\end{proof}

\begin{figure}[t]
\centering
\begin{pspicture*}(-0.5,-0.65)(11.0,2.0)
\psline[linecolor=black,linewidth=0.02]{-}(0,0)(10,0)
\psline[linecolor=black,linewidth=0.05]{-}(0.0,-0.1)(0.0,+0.1)
\psline[linecolor=black,linewidth=0.05]{-}(10.0,-0.1)(10.0,+0.1)
\psline[linecolor=black,linewidth=0.05]{-}(7.0,-0.1)(7.0,+0.1)
\psline[linecolor=black,linewidth=0.05]{-}(7.0,+0.3)(7.0,+0.5)
\psline[linecolor=black,linewidth=0.05]{-}(7.0,+0.4)(7.5,+0.4)
\psline[linecolor=black,linewidth=0.05]{-}(7.5,+0.3)(7.5,+0.5)
\psline[linecolor=black,linewidth=0.05]{-}(7.6,+0.3)(7.6,+0.5)
\psline[linecolor=black,linewidth=0.05]{-}(7.6,+0.4)(8.1,+0.4)
\psline[linecolor=black,linewidth=0.05]{-}(8.1,+0.3)(8.1,+0.5)
%
%
\pscircle[fillcolor=black,fillstyle=solid,linewidth=0.05,linecolor=black](8.4,0.4){0.02}
\pscircle[fillcolor=black,fillstyle=solid,linewidth=0.05,linecolor=black](8.65,0.4){0.02}
\pscircle[fillcolor=black,fillstyle=solid,linewidth=0.05,linecolor=black](8.9,0.4){0.02}
\pscircle[fillcolor=black,fillstyle=solid,linewidth=0.05,linecolor=black](9.15,0.4){0.02}
%
%
\psline[linecolor=black,linewidth=0.05]{-}(9.5,+0.3)(9.5,+0.5)
\psline[linecolor=black,linewidth=0.05]{-}(9.5,+0.4)(10.0,+0.4)
\psline[linecolor=black,linewidth=0.05]{-}(10.0,+0.3)(10.0,+0.5)
\psline[linecolor=black,linewidth=0.05]{-}(7.0,1.0)(7.0,1.2)
\psline[linecolor=black,linewidth=0.05]{-}(7.0,1.2)(10.0,1.2)
\psline[linecolor=black,linewidth=0.05]{-}(10.0,1.0)(10.0,1.2)
\rput(0.0,-0.35){\textcolor{black}{$0$}}
\rput(10.0,-0.35){\textcolor{black}{$\nicefrac{1}{2}$}}
\rput(7.0,-0.35){\textcolor{black}{$\eta_u^{(AL)}$}}
\rput(7.25,0.7){\textcolor{black}{$\uptau$}}
\rput(7.85,0.7){\textcolor{black}{$\uptau$}}
\rput(9.75,0.7){\textcolor{black}{$\uptau$}}
\rput(8.5,1.6){\textcolor{black}{$\nicefrac{\left(1 + \beta\right)}{\left(1 - \beta\right)}$} in total}
\end{pspicture*}
\caption{The construction behind Algorithm~\ref{algo:upper-bound:denominator}. First we compute an upper bound on the noise rate; e.g., we can compute $\eta_{u}^{(AL)}$ using Algorithm~\ref{algo:noise:upperbound}. Then we divide the gap between $\eta_{u}^{(AL)}$ and $1/2$ into $(1+\beta)/(1-\beta)$ parts of length $\uptau_{\max}$, and we isolate the noise rate $\eta$ in an interval $[\eta_\ell, \eta_u]$ of length at most $2\uptau_{\max}$. The lower endpoint $\eta_\ell$ then satisfies $(1-2\eta)/(1-2\eta_\ell)\ge\beta$, which gives the upper bound on the denominator $1-2\eta$ of Lemma~\ref{lem:minority}.}\label{fig:noise-rate-lower-bound}
\end{figure}
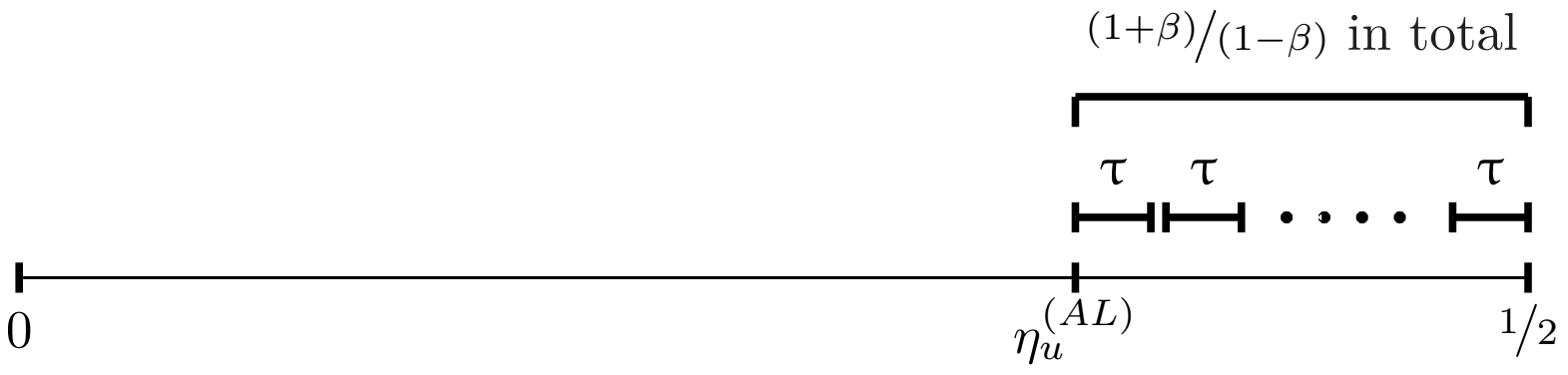

\fi

\begin{restatable}[Guarantees and sample complexity of Algorithm~\ref{algo:upper-bound:denominator}]{lemma}{lemalgodenominatorsamplecomplexity}\label{lem:sample-complexity:upper-bound-denominator}
Let $\Cc\subseteq\Hh$, where \Hh has finite VC dimension $d\ge 1$, and let $\beta\in(0,1)$.
With probability at least $1-\delta$, the values $\eta_\ell$ and $\eta_u^{(AL)}$ returned by Algorithm~\ref{algo:upper-bound:denominator} satisfy $0\le\eta_\ell\le\eta<\eta_u^{(AL)}<1/2$, $\frac{1-2\eta}{1-2\eta_\ell}\ge\beta$, and $1-2\eta_u^{(AL)}\ge\frac14(1-2\eta)$.
On the same event, with $\nu=(1-\beta)(1-2\eta)$ and $r^\star := 1 + \left\lceil \lg\left(1 - 2\eta\right)^{-1}\right\rceil$ (i.e., $r^\star$ as in Theorem~\ref{thm:upper-al:iterations-and-sample-size}), the number of examples is less than
\begin{displaymath}
r^\star+1+\frac{2^{14}}{3(1-2\eta)^2}\left(d\ln\frac{2^{13}}{(1-2\eta)^2}+\ln\frac{32}{\delta(1-2\eta)}\right)+\frac{2^{12}}{\nu^2}\left(d\ln\frac{2^{13}}{\nu^2}+\ln\frac{8}{\delta}\right),
\end{displaymath}
which is $\OO{\frac{1}{\nu^2}\left(d\ln\frac{2}{\nu}+\ln\frac{1}{\delta}\right)}$.
\end{restatable}

\ifproofsinline
\begin{proof}
\emph{Failure probability.}
Algorithm~\ref{algo:upper-bound:denominator} runs Algorithm~\ref{algo:noise:upperbound} with confidence parameter $\delta/2$ and Algorithm~\ref{algo:noise:bounded:direct} with parameters $(2\uptau_{\max},\delta/2)$, on independent samples.
By Theorem~\ref{thm:upper-al:iterations-and-sample-size}, Corollary~\ref{cor:upper-al:ineq}, Lemma~\ref{lem:samples:algorithm:noise-isolation:direct}, and a union bound, with probability at least $1-\delta$ we have simultaneously
(i) $\eta<\eta_u^{(AL)}<1/2$ and $1-2\eta_u^{(AL)}\ge\frac14(1-2\eta)$, and
(ii) the interval returned by Algorithm~\ref{algo:noise:bounded:direct} contains $\eta$ and has length at most $2\uptau_{\max}$.
On this event Lemma~\ref{CorAlgo4} gives $0\le\eta_\ell\le\eta$ and $\frac{1-2\eta}{1-2\eta_\ell}\ge\beta$.

\emph{Number of examples.}
By Theorem~\ref{thm:upper-al:iterations-and-sample-size} with $\delta/2$ in the place of $\delta$, the call to Algorithm~\ref{algo:noise:upperbound} uses fewer than $r^\star+\frac{2^{14}}{3(1-2\eta)^2}\left(d\ln\frac{2^{13}}{(1-2\eta)^2}+\ln\frac{32}{\delta(1-2\eta)}\right)$ examples.
For the call to Algorithm~\ref{algo:noise:bounded:direct}, 
since it holds that $1-2\eta_u^{(AL)}\ge\frac14(1-2\eta)$
and $1+\beta<2$, we have that for $\uptau_{\max}$ it holds that 
\begin{displaymath}
\uptau_{\max}=\frac12\left(1-2\eta_u^{(AL)}\right)\frac{1-\beta}{1+\beta}\ge\frac{(1-\beta)(1-2\eta)}{16}=\frac{\nu}{16}\,.
\end{displaymath}
Hence, Algorithm~\ref{algo:upper-bound:denominator}, 
due to the bound that follows (\ref{eq:muc}) uses
$\muc{\uptau_{\max}}{\delta/2}\le 1+\frac{2^{12}}{\nu^2}\left(d\ln\frac{2^{13}}{\nu^2}+\ln\frac{8}{\delta}\right)$ examples.
The sum of the two counts is the stated bound.

\emph{Asymptotic form.}
We use the two observations on asymptotic forms in Section~\ref{sec:preliminaries:tools}.
Moreover, since $\nu\le 1-2\eta$ and $d\ln\frac{32}{x}$ is non-increasing in $x$, the first term is at most of the order of the second one; in addition, $r^\star<2+\lg(1-2\eta)^{-1}$ and $\ln\frac{1}{1-2\eta}\le\ln\frac{1}{\nu}$.
\end{proof}

\fi

\subsection{A Lower Bound on \texorpdfstring{$\Delta=p_N-\eta$}{Delta = pN - eta}}\label{sec:lower-bound:delta}
We now switch our attention to the computation of a lower bound on the numerator $\Delta := p_N-\eta$ in the expression of Lemma~\ref{lem:minority}.
We will use Algorithm~\ref{algo:lower-bound:pN-eta} in order to calculate a lower bound on the numerator of Lemma~\ref{lem:minority} such that for some desired user-defined constant $\alpha\in(0, 1)$ we will calculate a lower bound $\Delta_\ell$ that satisfies $\Delta \ge \Delta_\ell \ge \alpha\Delta$.
In particular, in iteration $i$ the algorithm estimates the noise rate $\eta$ and the noisy prevalence $p_N$ within $\uptau_i = 2^{-3-i}$ of their true values.
For the noise rate (Line~\ref{algo:line:isolate-noise}) it calls Algorithm~\ref{algo:noise:bounded:direct} for an isolating interval of length at most $2\uptau_i$ and takes the midpoint $\hat{\eta}$.
For the noisy prevalence (Line~\ref{algo:line:hoeffding}) the procedure \texttt{Sample} draws $\left\lceil\ln\left(2^{i+2}/\delta\right)/(2\uptau_i^2)\right\rceil$ examples from \rcnoracle and returns the fraction $\hat{p_N}$ of positive labels; by Hoeffding's Inequality this estimate is within $\uptau_i$ of $p_N$ except with probability $\delta 2^{-i}/2$.
The difference $\hat{\Delta}=\hat{p_N}-\hat{\eta}$ is then within $2\uptau_i$ of $\Delta$.
The algorithm stops as soon as $\hat{\Delta}$ is at least $\uplambda_{\text{critical}}\uptau_i$, where $\uplambda_{\text{critical}}=2 + \frac{4}{1-\alpha}$: at that point the uncertainty $\uptau_i$ is small enough relative to $\Delta$.
Since $\hat{\Delta}$ may overestimate $\Delta$ by up to $2\uptau_i$, the algorithm returns $\Delta_\ell = \hat{\Delta}-2\uptau_i$.

\begin{algorithm}[ht]
\caption{Lower bound for the quantity $\Delta=p_N - \eta$}\label{algo:lower-bound:pN-eta}
\KwIn{\rcnoracle, $\alpha\in(0, 1)$, failure probability $\delta$}
\KwOut{$\Delta_\ell$ such that $\alpha\Delta \le \Delta_\ell \le \Delta$.}
\SetKwFunction{IsolateLabelNoise}{IsolateNoise}
\SetKwFunction{Sample}{Sample}
$\uplambda_{\text{critical}} \assign 2 + \frac{4}{1-\alpha}$;
\
$i \assign 0$\;\label{algo:lower-bound:pN-eta:lambda-assignment}
\Repeat{$\hat{\Delta} \ge \uplambda_{\text{critical}}\uptau_i$}{
$i \assign i + 1$;
\
$\uptau_i \assign 2^{-3-i}$\;
$[\eta_\ell, \eta_u] \assign $ \IsolateLabelNoise{$\rcnoracle, 2\uptau_i, \delta 2^{-i}/2$}\label{algo:line:isolate-noise}
\tcp*{Algorithm~\ref{algo:noise:bounded:direct}}
$\hat{\eta} \assign (\eta_\ell + \eta_u)/2$\;
$\hat{p_N} \assign $ \Sample{$\rcnoracle, \uptau_i, \delta 2^{-i}/2$}\label{algo:line:hoeffding}
\tcp*{Fraction of positive labels}
$\hat{\Delta} \assign \hat{p_N} - \hat{\eta}$\;
}\label{algo:lower-bound:pN-eta:criterion}
\Return $\Delta_\ell \assign \hat{\Delta} - 2\uptau_i$;
\end{algorithm}

\begin{restatable}[Correctness of the stopping rule of Algorithm~\ref{algo:lower-bound:pN-eta}]{lemma}{lemdeltacorrectness}\label{lem:Delta-lower}
Let $\alpha\in(0,1)$ and $\uplambda \ge 2 + 4/(1-\alpha)$.
Let $0\le\eta < p_N$ and $\Delta = p_N - \eta$.
Let $\uptau>0$ and let $\hat{p_N}$ and $\hat{\eta}$ be within $\uptau$ of $p_N$ and $\eta$, respectively.
Let $\hat{\Delta} = \hat{p_N} - \hat{\eta}$ and $\Delta_\ell = \hat{\Delta} - 2\uptau$.
If $\hat{\Delta} \ge \uplambda\uptau$, then
$\alpha\Delta \le \Delta_\ell \le \Delta$.
\end{restatable}

\ifproofsinline
\begin{proof}
Figure~\ref{fig:Delta} shows the quantities involved.
Since $\hat{p_N}$ and $\hat{\eta}$ are within $\uptau$ of $p_N$ and $\eta$,
\begin{align*}
\hat{\Delta}&=\hat{p_N} - \hat{\eta} \ge (p_N - \uptau) - (\eta + \uptau) = \Delta - 2\uptau =: \hat{\Delta}_{\min}\,,\\
\hat{\Delta}&=\hat{p_N} - \hat{\eta} \le (p_N + \uptau) - (\eta - \uptau) = \Delta + 2\uptau =: \hat{\Delta}_{\max}\,.
\end{align*}
Since $\Delta_\ell = \hat{\Delta} - 2\uptau$, we obtain
\begin{equation}\label{eq:delta-ell-bounded}
    \Delta - 4\uptau \le \Delta_\ell \le \Delta\,.
\end{equation}
This justifies that $\Delta_\ell$ is indeed a lower bound for the quantity $\Delta$ regardless of the value of $\uptau$ as $\Delta_{\ell}$ can never exceed the quantity $\Delta$.
It remains to show that $\Delta_{\ell} \ge \alpha\Delta$ when $\hat{\Delta} \ge \uplambda\uptau$.
In that case $\uplambda\uptau\le\hat{\Delta}\le\Delta+2\uptau$, and since $\uplambda>2$,
\begin{displaymath}
    \uptau \le \frac{\Delta}{\uplambda - 2}\le\frac{(1-\alpha)\Delta}{4}\,,
\end{displaymath}
where the last inequality uses $\uplambda \ge 2 + \frac{4}{1-\alpha}$.
Substituting $4\uptau \le (1-\alpha)\Delta$ in (\ref{eq:delta-ell-bounded}) gives $\Delta_\ell\ge\alpha\Delta$.
\end{proof}

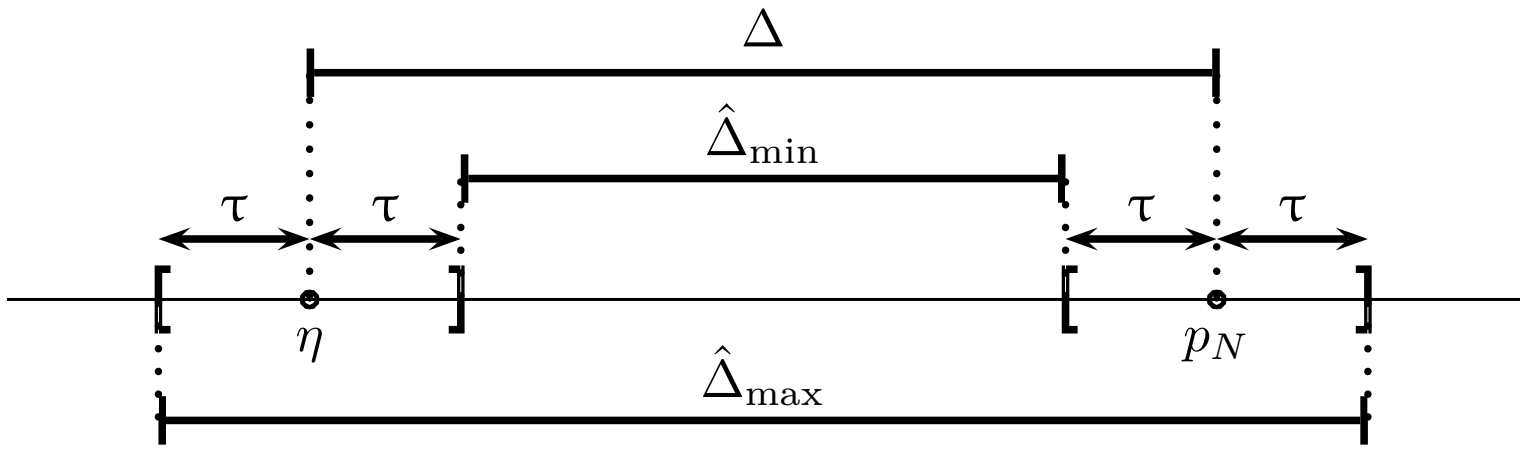
\begin{figure}[ht]
\centering
\begin{pspicture*}(0,-1.0)(10,2.0)
\psline[linecolor=black,linewidth=0.05]{-}(1.08,0.2)(1.0,0.2)(1.0,-0.2)(1.08,-0.2)
\psline[linecolor=black,linewidth=0.05]{-}(2.92,0.2)(3.0,0.2)(3.0,-0.2)(2.92,-0.2)
\psline[linecolor=black,linewidth=0.05]{-}(7.08,0.2)(7.0,0.2)(7.0,-0.2)(7.08,-0.2)
\psline[linecolor=black,linewidth=0.05]{-}(8.92,0.2)(9.0,0.2)(9.0,-0.2)(8.92,-0.2)
\psline[linecolor=black,linewidth=0.05]{<->}(1.0,0.4)(2.0,0.4)
\psline[linecolor=black,linewidth=0.05]{<->}(2.0,0.4)(3.0,0.4)
\psline[linecolor=black,linewidth=0.05]{<->}(7.0,0.4)(8.0,0.4)
\psline[linecolor=black,linewidth=0.05]{<->}(8.0,0.4)(9.0,0.4)
\psline[linecolor=black,linewidth=0.05]{|-|}(3.0,0.8)(7.0,0.8)
\psline[linecolor=black,linewidth=0.05,linestyle=dotted]{-}(3,0)(3,0.8)
\psline[linecolor=black,linewidth=0.05,linestyle=dotted]{-}(7,0)(7,0.8)
\rput(5,1.1){\textcolor{black}{$\hat{\Delta}_{\min}$}}
\psline[linecolor=black,linewidth=0.05]{|-|}(1.0,-0.8)(9.0,-0.8)
\psline[linecolor=black,linewidth=0.05,linestyle=dotted]{-}(1,0)(1,-0.8)
\psline[linecolor=black,linewidth=0.05,linestyle=dotted]{-}(9,0)(9,-0.8)
\rput(5,-0.5){\textcolor{black}{$\hat{\Delta}_{\max}$}}
\psline[linecolor=black,linewidth=0.02]{-}(-0.5,0)(10.5,0)
\psline[linecolor=black,linewidth=0.05,linestyle=dotted]{-}(2,0)(2,1.5)
\psline[linecolor=black,linewidth=0.05,linestyle=dotted]{-}(8,0)(8,1.5)
\psline[linecolor=black,linewidth=0.05]{|-|}(1.98,1.5)(8.02,1.5)
\pscircle[fillcolor=black,fillstyle=solid,linewidth=0.1,linecolor=black](2,0){0.05}
\pscircle[fillcolor=black,fillstyle=solid,linewidth=0.1,linecolor=black](8,0){0.05}
\rput(2,-0.3){\textcolor{black}{$\eta$}}
\rput(8,-0.3){\textcolor{black}{$p_N$}}
\rput(5,1.8){\textcolor{black}{$\Delta$}}
\rput(1.5,0.6){\textcolor{black}{$\uptau$}}
\rput(2.5,0.6){\textcolor{black}{$\uptau$}}
\rput(7.5,0.6){\textcolor{black}{$\uptau$}}
\rput(8.5,0.6){\textcolor{black}{$\uptau$}}
\end{pspicture*}
\caption{The quantity $\Delta = p_N - \eta$ and its estimate. The estimates $\hat{\eta}$ and $\hat{p_N}$ lie within $\uptau$ of $\eta$ and $p_N$, so the estimate $\hat{\Delta}=\hat{p_N}-\hat{\eta}$ lies between $\hat{\Delta}_{\min}=\Delta-2\uptau$ and $\hat{\Delta}_{\max}=\Delta+2\uptau$.}\label{fig:Delta}
\end{figure}

\fi

As a concrete example, for $\alpha=1/2$, the stopping threshold is $\uplambda_{\text{critical}}=10$.

\begin{restatable}[Guarantees and sample complexity of Algorithm~\ref{algo:lower-bound:pN-eta}]{lemma}{lemdeltacomplexity}\label{lem:algo-complexity}
Let $\Cc\subseteq\Hh$, where \Hh has finite VC dimension $d\ge 1$, and let $\alpha\in(0,1)$.
With probability at least $1-\delta$, Algorithm~\ref{algo:lower-bound:pN-eta} returns a lower bound $\Delta_\ell$ satisfying $\alpha\Delta\le\Delta_\ell\le\Delta$ within
$K_\alpha=\left\lceil\lg\left(\frac{2-\alpha}{2p(1-2\eta)(1-\alpha)}\right)\right\rceil$
iterations.
On the same event, with $\nu=p(1-2\eta)(1-\alpha)$, it performs at most $K_\alpha$ ERM computations and the number of examples is less than
\begin{displaymath}
2K_\alpha+\frac{2^{14}}{3\nu^2}\left(d\ln\frac{2^{13}}{\nu^2}+\ln\frac{16}{\delta\nu}\right)+\frac{2^{9}}{3\nu^2}\ln\frac{8}{\delta\nu}\,,
\end{displaymath}
which is $\OO{\frac{1}{\nu^2}\left(d\ln\frac{2}{\nu}+\ln\frac{1}{\delta}\right)}$.
\end{restatable}

\ifproofsinline
\begin{proof}
Recall that $\uptau_i=2^{-3-i}$, $\uplambda_{\text{critical}}=2+4/(1-\alpha)$, and $\Delta=p_N-\eta=p(1-2\eta)>0$ by Lemma~\ref{lem:minority}.
A direct calculation gives $\frac{2+\uplambda_{\text{critical}}}{8\Delta}=\frac{2-\alpha}{2p(1-2\eta)(1-\alpha)}$, so that $K_\alpha=\left\lceil\lg\frac{2+\uplambda_{\text{critical}}}{8\Delta}\right\rceil$.

\emph{Step 1: the estimates of every iteration are accurate.}
In iteration $i$, the call to Algorithm~\ref{algo:noise:bounded:direct} with parameters $(2\uptau_i,\delta 2^{-i}/2)$ returns, by Lemma~\ref{lem:samples:algorithm:noise-isolation:direct}, an interval $[\eta_\ell,\eta_u]$ that contains $\eta$ and has length at most $2\uptau_i$, except with probability $\delta 2^{-i}/2$; in that case its midpoint $\hat{\eta}$ satisfies $\abs{\hat{\eta}-\eta}\le\uptau_i$.
The \texttt{Sample} step draws $n_i=\left\lceil\ln\left(2^{i+2}/\delta\right)/(2\uptau_i^2)\right\rceil$ examples and lets $\hat{p_N}$ be the fraction of positive labels; by Hoeffding's Inequality (Proposition~\ref{prop:Hoeffding}), $\abs{\hat{p_N}-p_N}<\uptau_i$ except with probability $2\naturalexp{-2n_i\uptau_i^2}\le\delta 2^{-i}/2$.
By the union bound, with probability at least $1-\sum_{i\ge 1}\delta 2^{-i}=1-\delta$ both estimates are within $\uptau_i$ of their targets in every iteration.
We condition on this.

\emph{Step 2: correctness.}
If the algorithm stops in iteration $i$ then $\hat{\Delta}\ge\uplambda_{\text{critical}}\uptau_i$, and Lemma~\ref{lem:Delta-lower} gives $\alpha\Delta\le\Delta_\ell\le\Delta$.

\emph{Step 3: number of iterations.}
In every iteration $\hat{\Delta}=\hat{p_N}-\hat{\eta}\ge(p_N-\uptau_i)-(\eta+\uptau_i)=\Delta-2\uptau_i$.
So the stopping test succeeds as soon as $\Delta-2\uptau_i\ge\uplambda_{\text{critical}}\uptau_i$, that is, $\uptau_i\le\frac{\Delta}{2+\uplambda_{\text{critical}}}$, that is, $2^i\ge\frac{2+\uplambda_{\text{critical}}}{8\Delta}$.
This holds for $i=K_\alpha$.
Each iteration performs one ERM computation.

\emph{Step 4: number of examples.}
Since $K_\alpha<1+\lg\frac{2-\alpha}{2\nu}$ we have $2^{K_\alpha}<\frac{2-\alpha}{\nu}<\frac{2}{\nu}$, and therefore $\uptau_i\ge\uptau_{K_\alpha}>\frac{\nu}{16}$ for all $i\le K_\alpha$.
By the bound that follows (\ref{eq:muc}), the call to Algorithm~\ref{algo:noise:bounded:direct} in iteration $i$ uses
$\muc{\uptau_i}{\delta 2^{-i}/2}\le 1+4^{i+5}\left(d\ln\frac{2^{13}}{\nu^2}+\ln\frac{2^{i+3}}{\delta}\right)$
examples, and $n_i\le 1+2^{2i+5}\ln\frac{2^{i+2}}{\delta}$.
Summing over $i\le K_\alpha$ and using $\sum_{i=1}^{K_\alpha}4^{i+5}<\frac{4^{K_\alpha+6}}{3}<\frac{2^{14}}{3\nu^2}$, $\sum_{i=1}^{K_\alpha}2^{2i+5}<\frac{2^{2K_\alpha+7}}{3}<\frac{2^{9}}{3\nu^2}$, and $2^{K_\alpha+3}<\frac{16}{\nu}$, the total number of examples is less than
\begin{displaymath}
2K_\alpha+\frac{2^{14}}{3\nu^2}\left(d\ln\frac{2^{13}}{\nu^2}+\ln\frac{16}{\delta\nu}\right)+\frac{2^{9}}{3\nu^2}\ln\frac{8}{\delta\nu}\,,
\end{displaymath}
which is the stated bound.

\emph{Asymptotic form.}
We use the two observations on asymptotic forms in Section~\ref{sec:preliminaries:tools} together with $K_\alpha<1+\lg\frac{2}{\nu}$ and $\ln\frac{16}{\nu}\le 4\ln\frac{2}{\nu}$.
\end{proof}

\fi

\subsection{A Two-Sided Estimate of the Prevalence}\label{sec:prevalence:estimate}
We now combine the two algorithms.
Besides the lower bound $p_b$, the same quantities give an upper bound $p_u$ on the prevalence: on the events of Lemmas~\ref{lem:sample-complexity:upper-bound-denominator} and~\ref{lem:algo-complexity} we have $\Delta\le\Delta_\ell/\alpha$, which is the guarantee $\alpha\Delta\le\Delta_\ell$ of Algorithm~\ref{algo:lower-bound:pN-eta} rearranged, and $1-2\eta>1-2\eta_u^{(AL)}$.

\begin{restatable}[Estimating the prevalence]{theorem}{thmprevalence}\label{thm:prevalence}
Let $\Cc\subseteq\Hh$, where \Hh has finite VC dimension $d\ge 1$, let the noise rate be $\eta\in[0,1/2)$, let $p\in(0,1/2)$ be the prevalence, and let $\delta\in(0,1)$ and $\alpha,\beta\in(0,1)$.
Run Algorithm~\ref{algo:upper-bound:denominator} with $(\beta,\delta/2)$ to obtain $\eta_\ell$ and $\eta_u^{(AL)}$, run Algorithm~\ref{algo:lower-bound:pN-eta} with $(\alpha,\delta/2)$ to obtain $\Delta_\ell$, and let
\begin{displaymath}
p_b:=\frac{\Delta_\ell}{1-2\eta_\ell}\,,\qquad p_u:=\frac{\Delta_\ell}{\alpha\left(1-2\eta_u^{(AL)}\right)}\,.
\end{displaymath}
With probability at least $1-\delta$,
\begin{displaymath}
\alpha\beta\,p\;\le\;p_b\;\le\;p\;<\;p_u\;\le\;\frac{4}{\alpha\beta}\,p_b\,,
\end{displaymath}
and, in addition, $\eta_\ell\le\eta<\eta_u^{(AL)}$ and $1-2\eta_u^{(AL)}\ge\frac14(1-2\eta)$.
On the same event, with $\nu=\min\{1-\beta,\,p(1-\alpha)\}\cdot(1-2\eta)$, and $r^\star$ as in Theorem~\ref{thm:upper-al:iterations-and-sample-size}, the number of examples is less than
\begin{displaymath}
r^\star+1+2K_\alpha+\frac{2^{14}}{\nu^2}\left(d\ln\frac{2^{13}}{\nu^2}+\ln\frac{64}{\delta\nu}\right),
\end{displaymath}
which is $\OO{\frac{1}{\nu^2}\left(d\ln\frac{2}{\nu}+\ln\frac{1}{\delta}\right)}$, and the number of ERM computations is at most $2+\left\lceil\lg(1-2\eta)^{-1}\right\rceil+K_\alpha$, with $K_\alpha$ as in Lemma~\ref{lem:algo-complexity}.
\end{restatable}

\ifproofsinline
\begin{proof}
The two algorithms use independent samples and each is run with confidence parameter $\delta/2$.
By Lemma~\ref{lem:sample-complexity:upper-bound-denominator}, Lemma~\ref{lem:algo-complexity}, and the union bound, with probability at least $1-\delta$ we have
(i) $0\le\eta_\ell\le\eta<\eta_u^{(AL)}<1/2$, $1-2\eta_u^{(AL)}\ge\frac14(1-2\eta)$, and $\frac{1-2\eta}{1-2\eta_\ell}\ge\beta$; and
(ii) $\alpha\Delta\le\Delta_\ell\le\Delta$, where $\Delta=p_N-\eta$.
We assume (i) and (ii) for the rest of the proof.
By Lemma~\ref{lem:minority}, $p=\Delta/(1-2\eta)$, and $\Delta=p(1-2\eta)>0$.

\emph{Lower bound.} Since $\eta_\ell\le\eta$ we have $1-2\eta_\ell\ge 1-2\eta$, hence
\begin{displaymath}
p_b=\frac{\Delta_\ell}{1-2\eta_\ell}\le\frac{\Delta}{1-2\eta}=p\,.
\end{displaymath}
Moreover,
\begin{displaymath}
p_b=\frac{\Delta_\ell}{1-2\eta_\ell}\ge\frac{\alpha\Delta}{1-2\eta}\cdot\frac{1-2\eta}{1-2\eta_\ell}\ge\alpha\beta p\,.
\end{displaymath}

\emph{Upper bound.} Since $\Delta\le\Delta_\ell/\alpha$ and $1-2\eta>1-2\eta_u^{(AL)}>0$,
\begin{displaymath}
p=\frac{\Delta}{1-2\eta}<\frac{\Delta_\ell}{\alpha\left(1-2\eta_u^{(AL)}\right)}=p_u\,.
\end{displaymath}
Finally,
\begin{displaymath}
\frac{p_u}{p_b}=\frac{1-2\eta_\ell}{\alpha\left(1-2\eta_u^{(AL)}\right)}\le\frac{(1-2\eta)/\beta}{\alpha(1-2\eta)/4}=\frac{4}{\alpha\beta}\,.
\end{displaymath}

\emph{Examples and ERM computations.}
Let $\nu_1=(1-\beta)(1-2\eta)$ and $\nu_2=p(1-\alpha)(1-2\eta)$.
By Lemma~\ref{lem:sample-complexity:upper-bound-denominator} with $\delta/2$ in the place of $\delta$, Algorithm~\ref{algo:upper-bound:denominator} uses fewer than
\begin{displaymath}
r^\star+1+\frac{2^{14}}{3(1-2\eta)^2}\left(d\ln\frac{2^{13}}{(1-2\eta)^2}+\ln\frac{64}{\delta(1-2\eta)}\right)+\frac{2^{12}}{\nu_1^2}\left(d\ln\frac{2^{13}}{\nu_1^2}+\ln\frac{16}{\delta}\right)
\end{displaymath}
examples, and by Lemma~\ref{lem:algo-complexity} with $\delta/2$ in the place of $\delta$, Algorithm~\ref{algo:lower-bound:pN-eta} uses fewer than
\begin{displaymath}
2K_\alpha+\frac{2^{14}}{3\nu_2^2}\left(d\ln\frac{2^{13}}{\nu_2^2}+\ln\frac{32}{\delta\nu_2}\right)+\frac{2^{9}}{3\nu_2^2}\ln\frac{16}{\delta\nu_2}
\end{displaymath}
examples.
Since $\nu=\min\{\nu_1,\nu_2\}\le 1-2\eta$, each of $(1-2\eta)^{-2}$, $\nu_1^{-2}$, $\nu_2^{-2}$ is at most $\nu^{-2}$, and each of the three expressions in parentheses, as well as the last logarithm, is at most $d\ln\frac{2^{13}}{\nu^2}+\ln\frac{64}{\delta\nu}$.
The stated bound follows because $\frac{2^{14}}{3}+2^{12}+\frac{2^{14}}{3}+\frac{2^{9}}{3}=\frac{45568}{3}<2^{14}$.

The asymptotic form follows from the two observations on asymptotic forms in Section~\ref{sec:preliminaries:tools}, where the additive terms are handled as in Lemmas~\ref{lem:sample-complexity:upper-bound-denominator} and~\ref{lem:algo-complexity}.

Algorithm~\ref{algo:upper-bound:denominator} performs at most $1+\left\lceil\lg(1-2\eta)^{-1}\right\rceil$ ERM computations in Algorithm~\ref{algo:noise:upperbound} (Theorem~\ref{thm:upper-al:iterations-and-sample-size}) and one more in Algorithm~\ref{algo:noise:bounded:direct}; Algorithm~\ref{algo:lower-bound:pN-eta} performs at most $K_\alpha$ ERM computations (Lemma~\ref{lem:algo-complexity}).
\end{proof}

\fi

As an example, for $\alpha=\beta=1/2$, Theorem~\ref{thm:prevalence} gives $p/4\le p_b\le p<p_u\le 16\,p_b$ using $\OO{\frac{1}{p^2(1-2\eta)^2}\left(d\ln\frac{2}{p(1-2\eta)}+\ln\frac{1}{\delta}\right)}$ examples.
The quadratic dependence on $1/(p(1-2\eta))$ arises because we estimate $p_N$ and $\eta$ additively, and these estimates have to be accurate enough so that we can resolve their difference $p_N-\eta=p(1-2\eta)$.
To put this in perspective, when the labels are clean,~\citet[Lemma~3.1]{Imbalanced:DiochnosTrafalis} obtain $p/8\le p_b<p$ using $\OO{p^{-2}\ln(1/(p\delta))}$ examples.
Hence, Theorem~\ref{thm:prevalence} can be seen as an extension of that lemma to the case where the labels are affected by random classification noise.
We stress that we are comparing the two procedures here; we do not claim that a quadratic dependence on $1/p$ is necessary for estimating the prevalence.

\section{PAC Imbalanced Learning through Prevalence and Noise Isolation}\label{sec:learning}
We now put everything together.
Algorithm~\ref{algo:main} computes the lower bound $p_b$ of Theorem~\ref{thm:prevalence}, sets the accuracy that Corollary~\ref{cor:characterization:pb} asks for, and minimizes the disagreements on a sample that is large enough for this accuracy under the noise rate bound $\eta_u^{(AL)}$ that it has computed along the way.

\begin{algorithm}[ht]
\caption{PAC imbalanced learning through noise isolation}\label{algo:main}
\KwIn{\rcnoracle; $\varepsilon,\delta,\gamma,\vartheta\in(0,1)$; $\alpha,\beta\in(0,1)$}
\KwOut{$h\in\Hh$}
$(\eta_\ell,\eta_u^{(AL)})\assign$ output of Algorithm~\ref{algo:upper-bound:denominator} on inputs \rcnoracle, $\beta$, $\delta/3$\;
$\Delta_\ell\assign$ output of Algorithm~\ref{algo:lower-bound:pN-eta} on inputs \rcnoracle, $\alpha$, $\delta/3$\;
$p_b\assign\Delta_\ell/(1-2\eta_\ell)$\tcp*{Lower bound on the prevalence (Theorem~\ref{thm:prevalence})}
$\varepsilon_1\assign\min\{\varepsilon,\gamma p_b,\vartheta p_b\}$\;\label{algo:main:line:varepsilon1}
$\uptau\assign\varepsilon_1\left(1-2\eta_u^{(AL)}\right)/2$\;\label{algo:main:line:uptau}
$\sample\assign$ \muc{\uptau}{\delta/3} fresh examples from \rcnoracle\;
\Return $h\in\argmin_{h'\in\Hh}\aemprisk{S}{h'}$;
\end{algorithm}

\begin{restatable}[PAC imbalanced learning through noise isolation]{theorem}{thmnoiseroute}\label{thm:main}
Let $\Cc\subseteq\Hh$, where \Hh has finite VC dimension $d\ge 1$, let the noise rate be $\eta\in[0,1/2)$, let $p\in(0,1/2)$ be the prevalence, and let $\varepsilon,\delta,\gamma,\vartheta\in(0,1)$ and $\alpha,\beta\in(0,1)$.
With probability at least $1-\delta$, Algorithm~\ref{algo:main} returns a hypothesis $h$ such that
\begin{displaymath}
\arisk{\oracle}{h}<\varepsilon,\quad\arecall{\oracle}{h}\ge 1-\gamma,\quad\aprecision{\oracle}{h}\ge 1-\vartheta\,.
\end{displaymath}
On the same event, with $\varepsilon_0=\min\{\varepsilon,\alpha\beta\gamma p,\alpha\beta\vartheta p\}$ and $\nu=\min\{1-\beta,\,p(1-\alpha)\}\cdot(1-2\eta)$, and $r^\star$ as in Theorem~\ref{thm:upper-al:iterations-and-sample-size}, the number of examples is less than
\begin{displaymath}
r^\star+2+2K_\alpha+\frac{2^{10}}{\varepsilon_0^2(1-2\eta)^2}\left(d\ln\frac{2^{11}}{\varepsilon_0^2(1-2\eta)^2}+\ln\frac{12}{\delta}\right)+\frac{2^{14}}{\nu^2}\left(d\ln\frac{2^{13}}{\nu^2}+\ln\frac{96}{\delta\nu}\right),
\end{displaymath}
which is
\begin{displaymath}
\OO{\frac{1}{\varepsilon_0^2(1-2\eta)^2}\left(d\ln\frac{2}{\varepsilon_0(1-2\eta)}+\ln\frac1\delta\right)+\frac{1}{\nu^2}\left(d\ln\frac{2}{\nu}+\ln\frac{1}{\delta}\right)},
\end{displaymath}
and the number of ERM computations is at most $3+\left\lceil\lg(1-2\eta)^{-1}\right\rceil+K_\alpha$, with $K_\alpha$ as in Lemma~\ref{lem:algo-complexity}.
The algorithm is given neither the noise rate nor the prevalence.
\end{restatable}

\ifproofsinline
\begin{proof}
The first two lines of Algorithm~\ref{algo:main} are the procedure of Theorem~\ref{thm:prevalence} with confidence parameter $2\delta/3$, and the last sample is independent of them.

\emph{Step 1: the estimation stage.}
By Theorem~\ref{thm:prevalence}, with probability at least $1-2\delta/3$ we have $\alpha\beta p\le p_b\le p$, $\eta<\eta_u^{(AL)}<1/2$, and $1-2\eta_u^{(AL)}\ge\frac14(1-2\eta)$.
We assume these properties in the rest of the proof.
Then $\varepsilon_0\le\varepsilon_1\le\min\{\varepsilon,\gamma p,\vartheta p\}$.

\emph{Step 2: the final ERM computation.}
Recall that $\varepsilon_1=\min\{\varepsilon,\gamma p_b,\vartheta p_b\}$ and $\uptau=\varepsilon_1\left(1-2\eta_u^{(AL)}\right)/2$ are set in Lines~\ref{algo:main:line:varepsilon1} and~\ref{algo:main:line:uptau} of Algorithm~\ref{algo:main}. 
The sample \sample consists of fresh examples, and due to Lemma~\ref{lem:uc}, applied for every outcome of the estimation stage, with probability at least $1-\delta/3$ the sample \sample is uniformly $\uptau$-good.

On this event, let $h$ be the hypothesis that the algorithm returns.
Since $h$ minimizes the empirical disagreement rate over \Hh and $c\in\Hh$, and since $S$ is uniformly $\uptau$-good,
\begin{displaymath}
\arisk{\rcnoracle}{h}<\aemprisk{S}{h}+\uptau\le\aemprisk{S}{c}+\uptau<\arisk{\rcnoracle}{c}+2\uptau=\eta+2\uptau\,.
\end{displaymath}
By Fact~\ref{fact:RCN-hypotheses-ordering}, $\arisk{\rcnoracle}{h}=\eta+(1-2\eta)\,\arisk{\oracle}{h}$. 
Hence $\arisk{\oracle}{h}<2\uptau/(1-2\eta)$, which is Lemma~\ref{lem:good}(b).
Substituting the value of $\uptau$,
\begin{displaymath}
\arisk{\oracle}{h}<\frac{2\uptau}{1-2\eta}=\varepsilon_1\cdot\frac{1-2\eta_u^{(AL)}}{1-2\eta}<\varepsilon_1\,,
\end{displaymath}
because $\eta<\eta_u^{(AL)}$ by Step~1.
The algorithm does not know $\eta$; using the known quantity $1-2\eta_u^{(AL)}<1-2\eta$ in the definition of $\uptau$ is what makes the last inequality hold.

Hence $\arisk{\oracle}{h}<\min\{\varepsilon,\gamma p_b,\vartheta p_b\}$ with $p_b\le p$, and Corollary~\ref{cor:characterization:pb} shows that $h$ satisfies the three requirements.
By the union bound over the events of Steps~1 and~2, the total failure probability is at most $2\delta/3+\delta/3=\delta$.

\emph{Step 3: number of examples and ERM computations.}
By Theorem~\ref{thm:prevalence} with $2\delta/3$ in the place of $\delta$, the estimation stage uses fewer than $r^\star+1+2K_\alpha+\frac{2^{14}}{\nu^2}\left(d\ln\frac{2^{13}}{\nu^2}+\ln\frac{96}{\delta\nu}\right)$ examples.
For the last stage, $\uptau\ge\frac12\varepsilon_0\cdot\frac14(1-2\eta)=\varepsilon_0(1-2\eta)/8$, so by the bound that follows (\ref{eq:muc}),
\begin{displaymath}
\muc{\uptau}{\delta/3}\le 1+\frac{2^{10}}{\varepsilon_0^2(1-2\eta)^2}\left(d\ln\frac{2^{11}}{\varepsilon_0^2(1-2\eta)^2}+\ln\frac{12}{\delta}\right).
\end{displaymath}
The sum of the two counts is the stated bound.

The asymptotic form follows from the two observations on asymptotic forms in Section~\ref{sec:preliminaries:tools}, where the additive terms are handled as in Theorem~\ref{thm:prevalence}.
The estimation stage performs at most $2+\left\lceil\lg(1-2\eta)^{-1}\right\rceil+K_\alpha$ ERM computations and the last stage one.
\end{proof}

\fi

For constant $\alpha$ and $\beta$ we have $\nu\ge\min\{1-\alpha,1-\beta\}\,p(1-2\eta)$, which is at least a constant times $\varepsilon_0(1-2\eta)$; hence the second term is at most a constant times the first one, apart from the additional logarithmic term $\ln\frac{1}{p(1-2\eta)}$, and the number of examples takes a simple form.

\begin{corollary}[Sample size of Algorithm~\ref{algo:main} for $\alpha=\beta=1/2$]\label{cor:main}
Let $\varepsilon_\star=\min\{\varepsilon,\gamma p,\vartheta p\}$.
With $\alpha=\beta=1/2$, Algorithm~\ref{algo:main} satisfies the guarantees of Theorem~\ref{thm:main} using fewer than
\begin{displaymath}
r^\star+2+2K_{1/2}+\frac{81920}{\varepsilon_\star^2(1-2\eta)^2}\left(d\ln\frac{2^{15}}{\varepsilon_\star^2(1-2\eta)^2}+\ln\frac{192}{\delta p(1-2\eta)}\right)
\end{displaymath}
examples, which is $\OO{\frac{1}{\varepsilon_\star^2(1-2\eta)^2}\left(d\ln\frac{1}{\varepsilon_\star(1-2\eta)}+\ln\frac{1}{\delta}\right)}$, and $\OO{\lg\frac{1}{p(1-2\eta)}}$ ERM computations, where $K_{1/2}=\left\lceil\lg\frac{3}{2p(1-2\eta)}\right\rceil$.
\end{corollary}
\begin{proof}
For $\alpha=\beta=1/2$ we have $\varepsilon_0=\min\{\varepsilon,\gamma p/4,\vartheta p/4\}\ge\varepsilon_\star/4$ and, since $p<1/2$, $\nu=\frac12p(1-2\eta)$.
As $\gamma,\vartheta<1$ we have $\varepsilon_\star<p$, hence $\nu>\varepsilon_\star(1-2\eta)/2$.
Hence, in the bound of Theorem~\ref{thm:main}, the term of the final stage is at most $\frac{2^{14}}{\varepsilon_\star^2(1-2\eta)^2}\left(d\ln\frac{2^{15}}{\varepsilon_\star^2(1-2\eta)^2}+\ln\frac{12}{\delta}\right)$ and the term of the estimation stage is less than $\frac{2^{16}}{\varepsilon_\star^2(1-2\eta)^2}\left(d\ln\frac{2^{15}}{\varepsilon_\star^2(1-2\eta)^2}+\ln\frac{192}{\delta p(1-2\eta)}\right)$, where we use $\ln\frac{96}{\delta\nu}=\ln\frac{192}{\delta p(1-2\eta)}$.
The stated bound follows because $2^{14}+2^{16}=81920$.

\emph{Asymptotic form.}
Since $d\ln\frac{32c}{x}\le(1+\log_{32}c)\,d\ln\frac{32}{x}$ for $c\ge 1$ and $x\in(0,1]$ (Section~\ref{sec:preliminaries:tools}), we have $d\ln\frac{2^{15}}{x}\le 3\,d\ln\frac{32}{x}$.
Moreover, $d\ln\frac{32}{x^2}\le 7\,d\ln\frac{1}{x}$ for $x\in(0,1/2]$, which we use with $x=\varepsilon_\star(1-2\eta)<1/2$.
Finally, $\ln\frac{1}{p(1-2\eta)}<\ln\frac{1}{\varepsilon_\star(1-2\eta)}$, and $r^\star$ and $K_{1/2}$ are $\OO{\lg\frac{1}{p(1-2\eta)}}$.
\end{proof}

\section{Discussion}\label{sec:discussion}

\subsection{Computation and Parameter Choices}\label{sec:discussion:cost}\label{sec:discussion:sensitivity}
Table~\ref{tab:erm-calls} summarizes the number of ERM computations that each one of our procedures performs.
In particular, Algorithm~\ref{algo:main} performs a number of ERM computations that is logarithmic in $1/(p(1-2\eta))$, and apart from these computations the algorithm only counts labels and performs simple arithmetic.
Moreover, since the sample sizes in the successive rounds of Algorithms~\ref{algo:noise:upperbound} and~\ref{algo:lower-bound:pN-eta} grow geometrically, the total number of examples that each one of these two algorithms draws is within a constant factor of the size of the sample of its last round.
Having said that, the running time depends on how expensive it is to perform ERM over \Hh, and this can be a computationally hard problem; for example, finding a monotone conjunction that minimizes the disagreements with a given sample is $NP$-hard~\citep{Noise:Misclassification}.
For this reason our results are statements about the number of examples and the number of calls to an ERM oracle.

Regarding the constants $\alpha,\beta\in(0,1)$, they determine how close the lower bound $p_b$ is to the prevalence, since $p_b\ge\alpha\beta p$.
There is a trade-off here.
On one hand, the closer $\alpha$ and $\beta$ are to $1$, the larger $p_b$ is, and thus the fewer examples are needed for the final ERM computation.
On the other hand, the number of examples that are used for estimating the prevalence grows as $(1-\alpha)^{-2}$ and $(1-\beta)^{-2}$.
We find $\alpha=\beta=1/2$ to be a convenient choice and this is the one that leads to Corollary~\ref{cor:main}.

\begin{table*}[ht]
\caption{Number of ERM computations.  Here $r^\star = 1 + \left\lceil\lg(1-2\eta)^{-1}\right\rceil$ bounds the number of rounds of Algorithm~\ref{algo:noise:upperbound} and $K_\alpha = \left\lceil\lg\left(\frac{2-\alpha}{2p(1-2\eta)(1-\alpha)}\right)\right\rceil$ the number of iterations of Algorithm~\ref{algo:lower-bound:pN-eta}.}\label{tab:erm-calls}
\vskip 0.1in
\centering\small
\begin{tabular}{@{}ll@{}}
\toprule
Procedure & ERM computations\\
\midrule
Algorithm~\ref{algo:noise:upperbound} (upper bound for $\eta$) & at most $r^\star$\\
Algorithm~\ref{algo:noise:bounded:direct} (isolate $\eta$ within $\xi$, single sample) & $1$\\
Algorithm~\ref{algo:noise:bounded:iterative} (isolate $\eta$ within $\xi$, subdivision; Appendix~\ref{sec:appendix:subdivision}) & $\left\lceil\lg(1/\xi)\right\rceil - 1$\\
Algorithm~\ref{algo:upper-bound:denominator} (upper bound for $1-2\eta$) & at most $r^\star+1$\\
Algorithm~\ref{algo:lower-bound:pN-eta} (lower bound for $p_N-\eta$) & at most $K_\alpha$\\
Theorem~\ref{thm:prevalence} (two-sided estimate of $p$) & at most $r^\star+K_\alpha+1$\\
Algorithm~\ref{algo:main} (Theorem~\ref{thm:main}) & at most $r^\star+K_\alpha+2$\\
\bottomrule
\end{tabular}
\end{table*}

\subsection{Clean-Label Guarantees and Misspecification}\label{sec:discussion:cohen}
\paragraph{Precision and Recall with Noisy Labels.}

\citet{Imbalanced:PAC:Mansour} study hypotheses that are set-valued in a setting where the learner receives only positive feedback.
In the agnostic version of their setting one cannot hope for an additive error that vanishes, and for this reason their guarantees are multiplicative; that is, the loss of the hypothesis that is returned is within a constant factor of the best loss that can be achieved in the class~\citep[Theorems~2 and~4]{Imbalanced:PAC:Mansour}.
Their sampling model and their loss functions are different from ours and hence the results are not directly comparable.
However, there is a more general point that we want to make: a guarantee on recall or on precision that is measured against the noisy labels need not say much about the clean labels.
To see this, note that even the target $c$ has recall
\[
\arecall{\rcnoracle}{c}=\frac{p(1-\eta)}{p(1-\eta)+(1-p)\eta}
\]
with respect to the noisy labels, and this quantity tends to zero as $p/\eta\to0$.
For example, for $p=0.01$ and $\eta=0.1$ the recall of $c$ against the noisy labels is below $0.1$.
Therefore, approximating within a constant factor a noisy-label loss that is not zero cannot give us clean-label losses that are arbitrarily small.
On the other hand, under realizability, Fact~\ref{fact:RCN-hypotheses-ordering} tells us that a hypothesis whose disagreement rate with the noisy examples exceeds $\eta$ by at most $\varepsilon'$ has clean risk at most $\varepsilon'/(1-2\eta)$.

\paragraph{Misspecification.}
Let us now see what happens when realizability fails.
Suppose that the best clean risk that can be achieved in \Hh is positive; that is, $\mathrm{OPT}=\inf_{h\in\Hh}\arisk{\oracle}{h}>0$.
Then, by Fact~\ref{fact:RCN-hypotheses-ordering} we have
\[
\inf_{h\in\Hh}\arisk{\rcnoracle}{h}
=\eta+(1-2\eta)\mathrm{OPT}.
\]
Hence, the minimum empirical disagreement rate that Algorithm~\ref{algo:noise:bounded:direct} computes is an estimate of $\eta+(1-2\eta)\mathrm{OPT}$ and not of $\eta$.
In other words, the algorithm cannot tell apart the noise from the approximation error, and as a consequence the guarantee on the prevalence that we proved in Theorem~\ref{thm:prevalence} no longer holds.

Some of our statements do survive.
First, on a uniformly $\uptau$-good sample every ERM hypothesis $h_S$ still satisfies
$\arisk{\oracle}{h_S}<\mathrm{OPT}+2\uptau/(1-2\eta)$;
the argument is the same as in Lemma~\ref{lem:good}(b), where instead of $c$ we now compare $h_S$ against hypotheses whose risk approaches the infimum.
Second, the bounds of Section~\ref{sec:characterization} are statements about a fixed hypothesis and do not need realizability: whenever $0<\arisk{\oracle}{h}<p$, applying Lemma~\ref{lem:characterization}(c) with $\gamma=\vartheta=\arisk{\oracle}{h}/p$ gives
\[
\min\{\arecall{\oracle}{h},\aprecision{\oracle}{h}\}
\ge 1-\frac{\arisk{\oracle}{h}}{p}.
\]
However, these two observations alone do not show that Algorithm~\ref{algo:main} as a whole is robust to misspecification.
In the other direction, by Lemma~\ref{lem:characterization}(d), every hypothesis that satisfies both the recall and the precision requirement has clean risk at most $(\gamma+\vartheta/(1-\vartheta))p$.
Hence, if $\mathrm{OPT}>(\gamma+\vartheta/(1-\vartheta))p$, then no hypothesis in \Hh can satisfy both requirements.

\subsection{Scope and Limitations}\label{sec:discussion:limitations}
Our analysis relies on two assumptions: \emph{(i)} every label is flipped independently with the same probability $\eta$, regardless of the instance and regardless of its true label, and \emph{(ii)} the target belongs to \Hh.
The two assumptions together imply that the smallest disagreement rate over \Hh equals $\eta$ (Fact~\ref{fact:RCN-hypotheses-ordering}), which is what noise isolation relies on, and the first assumption is also what gives us Lemma~\ref{lem:minority}, through which we recover the prevalence from the noisy labels.
When the noise rate depends on the class or on the instance, these identities do not hold in general.
We also assume that the instances that the learner sees are drawn from the same distribution \DD on which the guarantees are evaluated.
This excludes, for example, the situation studied by~\citet{Imbalanced:LocalizedMinority}, where minority examples are missing from the training data at a rate that depends on the instance.
In such a case both the prevalence and the conditional distribution of the minority class are distorted, and neither our estimate of the prevalence nor our guarantees on recall and precision transfer to the undistorted distribution.

The sample bounds of Section~\ref{sec:learning} are upper bounds for the procedure that we analyze, and we do not claim that they are tight.
In particular, the final stage relies on the classical analysis of minimizing disagreements (Corollary~\ref{cor:erm-uc}), which is quadratic in the inverse of the accuracy, whereas analyses with a linear dependence are known for learning under RCN~\citep{Book:Noise,PAC:Noise:MinDisagreement,PAC:Noise:Massart}; and the estimation of the prevalence costs a number of examples that is quadratic in $1/p$, which can be impractical under extreme imbalance.
Our focus is on certified estimates of the noise rate and of the prevalence from noisy examples, and on their composition into a learner, rather than on optimal rates.
If a positive lower bound on $p$ is known ahead of time, the estimation of the prevalence can be skipped.

Finally, our sample bounds are stated in terms of the VC dimension and therefore they do not explain the behavior of over-parameterized models, where the number of examples may not exceed the VC dimension of the hypothesis space.
Nevertheless, Corollary~\ref{cor:characterization:pb} makes no assumption about how a hypothesis was obtained: any hypothesis with clean risk below $\min\{\varepsilon,\gamma p_b,\vartheta p_b\}$ has the required recall and precision.
In this sense we see our results as complementary to empirical approaches for imbalanced data such as resampling and cost-sensitive learning~\citep{Imbalanced::Smote,Imbalanced::Survey2016}: we indicate how small the clean risk needs to be so that recall and precision are high, and, under realizability and random classification noise, how to obtain from noisy examples the lower bound $p_b$ on the prevalence that determines this value.

\section{Conclusion}\label{sec:conclusion}
Working with the realizability assumption that $\Cc \subseteq \Hh$, we studied PAC learning with high recall and high precision when the training examples are corrupted by random classification noise and neither the noise rate $\eta$, nor the rate $p$ of the minority class is known ahead of time.
The idea of our solution was to first isolate the noise rate within an interval of small length and then use this information in order to obtain a lower bound on the rate of the minority class; both estimates were obtained using noisy examples alone and both are certified in the sense that they come with guarantees that hold with high probability.
Combining these estimates with the algorithm that minimizes disagreements, we obtained a hypothesis that, with high probability, has simultaneously low error rate, high recall, and high precision with respect to the ground truth function.
Our results hold for hypothesis spaces that have finite VC dimension, as well as for finite hypothesis spaces.

There are several interesting directions for future work.
One direction is to extend our results to misspecified models; i.e., the case where the ground truth function does not necessarily appear in the hypothesis space.
Another direction is to design learners that exploit a difference between the requirements $\gamma$ and $\vartheta$ for recall and precision, instead of reducing both of them to the single tolerance $\min\{\gamma,\vartheta\}\,p$ on the error rate.
Finally, it would be interesting to study other models of noise, as well as to improve the bounds that we presented here.

\section*{Acknowledgements and Use of AI}
This material is based upon work supported by the U.S.~National Science Foundation under Grant No.~RISE-2019758. This work is part of the NSF AI Institute for Research on Trustworthy AI in Weather, Climate, and Coastal Oceanography (NSF AI2ES).
Keng-Hung Steven Lin is supported by the National Science and Technology Council (NSTC), Taiwan, under Grant No. NSTC 114-2811-E-002-066-MY2. The research of Ting-Hung Yu is supported by the National Science and Technology Council (NSTC), Taiwan, under Grant No. NSTC 115-2118-M-006-005-MY3.

The authors developed the methods and proved all the results related to finite hypothesis spaces on their own without any use of AI agents. This work happened before the NSF AI2ES project reached its conclusion.
At the time, Keng-Hung Steven Lin was a graduate student at the University of Oklahoma, and Ting-Hung Yu was a graduate student at the University of Iowa.

The observation that the precision of a hypothesis can be bounded through its error rate and the prevalence alone, without assuming that its recall is high, arose in discussions with Claude Fable 5.2 (Anthropic).
This observation is behind Lemma~\ref{lem:characterization}(c), which removes the restriction $\gamma\le 1/2$ of~\citet[Theorem~3.1]{Imbalanced:DiochnosTrafalis}.

Claude also provided an initial draft for Section~\ref{sec:discussion}.  In addition Claude provided a first draft on the conversion of several of the uniform convergence arguments for hypothesis spaces that have finite VC dimension that rely on Lemma~~\ref{lem:uc} rather than relying on the analysis of Hoeffding's inequality and union bound arguments that the authors had relied upon for finite hypothesis spaces.

Claude as well as ChatGPT Astra 6.2 (OpenAI) were also consulted to check proofs and constants, and were also used to polish the claims and the final presentation of the paper.  In every case the authors verified all statements and proofs and take full responsibility for the content of the paper.


\bibliography{main}
\bibliographystyle{tmlr}

\appendix

\section{Proofs of the Background Results on Random Classification Noise}\label{sec:appendix:background}
This appendix restates the results of Section~\ref{sec:background} and gives their proofs for completeness.
Lemma~\ref{lem:good}, Theorem~\ref{thm:upper-al:iterations-and-sample-size} for finite hypothesis spaces, Corollary~\ref{cor:upper-al:ineq}, and Theorem~\ref{PACwnoise} are due to~\citet{Noise:Misclassification} or follow directly from their arguments; the versions for hypothesis spaces of finite VC dimension are obtained by replacing the union bound over a finite hypothesis space with the uniform convergence sample size of Lemma~\ref{lem:uc}.

\lemgood*

\begin{proof}
Let $h_S$ be a minimizer of the empirical disagreement rate; it exists because the empirical disagreement rate takes at most $\abs{S}+1$ values.
By Fact~\ref{fact:RCN-hypotheses-ordering}, $\arisk{\rcnoracle}{h}=\eta+(1-2\eta)\arisk{\oracle}{h}\ge\eta=\arisk{\rcnoracle}{c}$ for every $h$.

(a) On the one hand, $\aemprisk{S}{h_S}\le\aemprisk{S}{c}<\arisk{\rcnoracle}{c}+\uptau=\eta+\uptau$.
On the other hand, $\aemprisk{S}{h_S}>\arisk{\rcnoracle}{h_S}-\uptau\ge\eta-\uptau$.

(b) $\eta+(1-2\eta)\arisk{\oracle}{h_S}=\arisk{\rcnoracle}{h_S}<\aemprisk{S}{h_S}+\uptau\le\aemprisk{S}{c}+\uptau<\eta+2\uptau$, so $(1-2\eta)\arisk{\oracle}{h_S}<2\uptau$.
\end{proof}


\thmvcal*

\begin{proof}
Let $t_r=2^{-(r+2)}$ and $\hat{\eta}_b^{(r)}=1/2-2^{-(r+1)}$ be the candidate of round $r$, and let $r^\star=1+\left\lceil\lg(1-2\eta)^{-1}\right\rceil$.
By Lemma~\ref{lem:uc} the sample $\sample_r$ fails to be uniformly $t_r$-good with probability at most $\delta 2^{-r}$, so with probability at least $1-\sum_{r\geq 1}\delta 2^{-r}=1-\delta$ all the samples are uniformly good.
We condition on this.
By Lemma~\ref{lem:good}(a), $\eta-t_r<\hat{R}_{\min}<\eta+t_r$ in every round.

\emph{Correctness.}
If the algorithm halts in round $r$ then $\eta-t_r<\hat{R}_{\min}<\hat{\eta}_b^{(r)}-t_r$, hence $\eta<\hat{\eta}_b^{(r)}=\eta_b<1/2$.

\emph{Termination.}
In round $r$ we have $\hat{R}_{\min}<\eta+t_r$, so the halting test succeeds as soon as $\eta+t_r\leq\hat{\eta}_b^{(r)}-t_r$, that is, $\eta\leq 1/2-2^{-r}$, that is, $r\geq 1+\lg(1-2\eta)^{-1}$.
This holds for $r=r^\star$, so the algorithm halts in some round $r_0\leq r^\star$.

\emph{Sample size.}
Since $r^\star<2+\lg(1-2\eta)^{-1}$ we have $2^{r^\star}<4/(1-2\eta)$, and therefore $t_r\ge t_{r^\star}>(1-2\eta)/16$ for all $r\le r^\star$.
By the bound that follows (\ref{eq:muc}), and since $d\ln\frac{32}{x}$ is non-increasing in $x$,
\begin{displaymath}
m_r=\muc{t_r}{\delta 2^{-r}}\leq 1+4^{r+4}\left(d\ln\frac{2^{13}}{(1-2\eta)^2}+\ln\frac{2^{r+2}}{\delta}\right).
\end{displaymath}
Summing over $r\leq r_0\leq r^\star$, using $\sum_{r=1}^{r^\star}4^{r+4}<4^{r^\star+5}/3<\frac{2^{14}}{3(1-2\eta)^2}$ and $2^{r+2}<\frac{16}{1-2\eta}$,
\begin{displaymath}
\sum_{r=1}^{r_0}m_r<r^\star+\frac{2^{14}}{3(1-2\eta)^2}\left(d\ln\frac{2^{13}}{(1-2\eta)^2}+\ln\frac{16}{\delta(1-2\eta)}\right).
\end{displaymath}
This is the stated bound.

\emph{Asymptotic form.}
We use the two observations on asymptotic forms in Section~\ref{sec:preliminaries:tools}.
Moreover, $r^\star<2+\lg(1-2\eta)^{-1}$ and $\ln\frac{16}{1-2\eta}\le 4\ln\frac{2}{1-2\eta}$.
\end{proof}


\corupperalineq*

\begin{proof}
On the event of Theorem~\ref{thm:upper-al:iterations-and-sample-size} the algorithm halts in some round $r \le 1 + \left\lceil \lg\left(1 - 2\eta\right)^{-1}\right\rceil$, so
\begin{displaymath}
2^r \le 2^{1 + \left\lceil \lg\left(1-2\eta\right)^{-1}\right\rceil}
< 2^{2 + \lg\left(1-2\eta\right)^{-1}}
= \frac{4}{1 - 2\eta}\,.
\end{displaymath}
The value returned in round $r$ is $\eta_b = \frac{1}{2} - 2^{-(r+1)}$.
Hence $1 - 2\eta_b = 2^{-r} > \frac{1}{4}\left(1 - 2\eta\right)$.
\end{proof}


\corermuc*

\begin{proof}
By Lemma~\ref{lem:uc}, with probability at least $1-\delta$ the sample is uniformly $\uptau$-good for $\uptau=\varepsilon(1-2\eta_b)/2$.
Then Lemma~\ref{lem:good}(b) gives $\arisk{\oracle}{h_S}<2\uptau/(1-2\eta)=\varepsilon(1-2\eta_b)/(1-2\eta)\le\varepsilon$.
\end{proof}



\makeatletter\providecommand{\tableinput}[1]{\input{#1} }\makeatother
\section{Isolating the Noise Rate by Subdivision}\label{sec:appendix:subdivision}
Algorithm~\ref{algo:noise:bounded:iterative} successively halves an interval containing $\eta$.
On a current interval $[\ell,u]$ of length $L$, it estimates $\eta$ within $L/8$ and selects one of three overlapping half-length subintervals.
Their overlap preserves coverage despite estimation error.
The procedure provides intermediate nested intervals, at a larger sampling and ERM cost than Algorithm~\ref{algo:noise:bounded:direct}.

\begin{algorithm}[ht]
\caption{Isolating the noise rate by subdivision}\label{algo:noise:bounded:iterative}
\KwIn{\rcnoracle, maximum interval length $\xi\in(0,1/2)$, failure probability $\delta$.}
\KwOut{Interval $\mathcal{I}\subseteq[0,1/2]$ of length at most $\xi$}
$\ell \assign 0$;
$u \assign 1/2$;
$j \assign 1$;
$J \assign \left\lceil\lg(1/\xi)\right\rceil$ \tcp*{Initially $\mathcal{I} = [\ell, u]$ has length $2^{-1}$}
\While{$u - \ell > \xi$}{
    $L \assign u - \ell$ \tcp*{$L = 2^{-j}$}
    $S_j \assign$ Draw $m_j = \muc{L/8}{\delta/J}$ examples from \rcnoracle\;\label{algo:noise:bounded:iterative:sample}
    $h^\star \assign \argmin_{h\in\Hh} \aemprisk{S_j}{h}$\;
    $r \assign \aemprisk{S_j}{h^\star}$\;
    \lIf{$r \le \ell + 3L/8$}{
        $(\ell, u) \assign (\ell,\ \ell + L/2)$
        \tcp*[f]{Refine left}
    }
    \lElseIf{$r \le \ell + 5L/8$}{
        $(\ell, u) \assign (\ell + L/4,\ \ell + 3L/4)$
        \tcp*[f]{Refine middle}
    }
    \lElse{
        $(\ell, u) \assign (\ell + L/2,\ u)$
        \tcp*[f]{Refine right}
    }
    $j \assign j + 1$\;
}
\Return $[\ell, u]$;
\end{algorithm}

In Algorithm~\ref{algo:noise:bounded:iterative} each assignment of the pair $(\ell,u)$ is simultaneous: the right-hand sides use the values of $\ell$ and $u$ from the beginning of the round.

\begin{restatable}[Isolate noise by subdivision]{lemma}{lemsubdivision}\label{lem:samples:algorithm:noise-isolation}
Let $\Cc\subseteq\Hh$, where \Hh has finite VC dimension $d\ge 1$, let $\xi\in(0,1/2)$ and $\delta\in(0,1)$, and let $J=\left\lceil\lg(1/\xi)\right\rceil\ge 2$.
Algorithm~\ref{algo:noise:bounded:iterative} performs exactly $J-1$ rounds, hence $J-1$ ERM computations, and it returns an interval $\mathcal{I}\subseteq[0,1/2]$ of length $2^{-J}\in(\xi/2,\xi]$.
With probability at least $1-\delta$, the noise rate $\eta$ belongs to the interval at the beginning of every round and to the returned interval $\mathcal{I}$.
The total number of examples $M=\sum_{j=1}^{J-1}m_j$ is deterministic and satisfies
\begin{displaymath}
M<J+\frac{4096}{3\,\xi^2}\left(d\ln\frac{2^{11}}{\xi^2}+\ln\frac{4J}{\delta}\right)=\OO{\frac{1}{\xi^2}\left(d\ln\frac{2}{\xi}+\ln\frac{1}{\delta}+\ln\lg\frac{1}{\xi}\right)}.
\end{displaymath}
\end{restatable}

\ifproofsinline
\begin{proof}
\emph{Rounds and length.}
The interval maintained by Algorithm~\ref{algo:noise:bounded:iterative} has length $2^{-1}$ initially, and in each of the three branches the new interval has half the length of the current one.
Hence its length at the beginning of round $j$ is $L=2^{-j}$.
The loop is executed while $2^{-j}>\xi$, that is, for $j=1,\ldots,J-1$, and upon exit the length is $2^{-J}$, where $\xi/2<2^{-J}\le\xi$ by the definition of $J$.
In each branch the new interval is contained in the current one, so $\mathcal{I}\subseteq[0,1/2]$.

\emph{Correctness.}
Let $\uptau_j=2^{-(j+3)}=L/8$.
By Lemma~\ref{lem:uc} and the choice of $m_j$, the sample $S_j$ is uniformly $\uptau_j$-good except with probability at most $\delta/J$.
By the union bound, the samples $S_1,\ldots,S_{J-1}$ are all good with probability at least $1-(J-1)\delta/J>1-\delta$.
We assume this event and show by induction that $\eta\in[\ell,u]$ at the beginning of every round and at the end.
This is true initially, since $[\ell,u]=[0,1/2]$.
Consider round $j$ with $\eta\in[\ell,u]$ and $L=u-\ell$.
By Lemma~\ref{lem:good}(a) the value $r=\min_{h\in\Hh}\aemprisk{S_j}{h}$ satisfies $\abs{r-\eta}<L/8$.
\begin{itemize}
\item If $r\le\ell+3L/8$, then $\eta<r+L/8\le\ell+L/2$, so $\eta\in[\ell,\ell+L/2]$.
\item If $\ell+3L/8<r\le\ell+5L/8$, then $\ell+L/4<r-L/8<\eta<r+L/8\le\ell+3L/4$, so $\eta\in[\ell+L/4,\ell+3L/4]$.
\item If $r>\ell+5L/8$, then $\eta>r-L/8>\ell+L/2$, so $\eta\in[\ell+L/2,u]$.
\end{itemize}
In each case the interval that contains $\eta$ is the one that the algorithm selects.

\emph{Number of examples.}
The sample sizes $m_1,\ldots,m_{J-1}$ do not depend on the examples, so $M$ is deterministic.
We use $\sum_{j=1}^{J-1}4^j=(4^J-4)/3$ and $1/\xi^2\le 4^J<4/\xi^2$, which follows from $\xi/2<2^{-J}\le\xi$.

By (\ref{eq:muc}) with $16/\uptau_j^2=4^{j+5}$ and $32/\uptau_j^2=2^{2j+11}$,
\begin{displaymath}
m_j\le 1+4^{j+5}\left(d\ln 2^{2j+11}+\ln\frac{4J}{\delta}\right).
\end{displaymath}
For $j\le J-1$ we have $2^{2j+11}\le 2^{9}\cdot 4^{J}<2^{11}/\xi^2$, and $\sum_{j=1}^{J-1}4^{j+5}=1024\cdot\frac{4^J-4}{3}<\frac{4096}{3\,\xi^2}$.
Therefore
\begin{displaymath}
M<J+\frac{4096}{3\,\xi^2}\left(d\ln\frac{2^{11}}{\xi^2}+\ln\frac{4J}{\delta}\right).
\end{displaymath}

\emph{Asymptotic form.}
We use the two observations on asymptotic forms in Section~\ref{sec:preliminaries:tools}.
Moreover, since $J<1+\lg(1/\xi)$ and $J\le 1/\xi^2$, the bound is $\OO{\frac{1}{\xi^2}\left(d\ln\frac{2}{\xi}+\ln\frac1\delta+\ln\lg\frac1\xi\right)}$.
\end{proof}

\fi

\paragraph{Comparison with single-sample isolation.}
Both algorithms satisfy the interface required by Section~\ref{sec:prevalence}.
Subdivision uses at least four times as many examples up to rounding, because its last round alone estimates $\eta$ within $2^{-(J+2)}\le\xi/4$ whereas Algorithm~\ref{algo:noise:bounded:direct} estimates $\eta$ within $\xi/2$, together with an extra $\xi^{-2}\ln J$ term in its sample bound, and $J-1$ rather than one ERM computation.
Its returned interval has length $2^{-J}\in(\xi/2,\xi]$, whereas single-sample isolation returns length $\xi$ unless clipping shortens it.
The intermediate intervals are available before the final precision is reached, although the allocation $\delta/J$ still depends on that precision.
Replacing it by $\delta2^{-j}$ in round $j$ removes this dependence at the cost of an additional $\xi^{-2}\ln(1/\xi)$ term.

\section{Finite Hypothesis Spaces}\label{sec:appendix:finite}
\providecommand{\mucfin}[2]{\ensuremath{m_{\mathrm{UC}}^{\mathrm{fin}}\left(#1, #2\right)}\xspace}
The main part of the paper treats hypothesis spaces of finite VC dimension.
This appendix gives the corresponding statements and proofs for a \emph{finite} hypothesis space \Hh with $\abs{\Hh}\ge 2$ and $\Cc\subseteq\Hh$.
A finite hypothesis space has VC dimension at most $\lg\abs{\Hh}$, so the results of the main part already apply to it with $d\le\lg\abs{\Hh}$; the direct treatment below replaces uniform convergence over a class of finite VC dimension by a union bound, which replaces the term $d\ln\frac{32}{x}$ of the main part by $\ln\abs{\Hh}$ and gives smaller constants.

\paragraph{Sample Size and Conventions.}
For $\uptau,\delta\in(0,1)$ we define the \emph{uniform convergence sample size for finite hypothesis spaces}
\begin{equation}\label{eq:mucfin}
\mucfin{\uptau}{\delta} := \left\lceil\frac{1}{2\uptau^2}\ln\frac{2\abs{\Hh}}{\delta}\right\rceil \le 1+\frac{1}{2\uptau^2}\ln\frac{2\abs{\Hh}}{\delta}\,.
\end{equation}
Throughout this appendix, Algorithms~\ref{algo:noise:upperbound}--\ref{algo:main} and Algorithm~\ref{algo:noise:bounded:iterative} are run with $\mucfin{\cdot}{\cdot}$ in the place of $\muc{\cdot}{\cdot}$; nothing else in the algorithms changes.
Furthermore, we use $r^\star=1+\left\lceil\lg(1-2\eta)^{-1}\right\rceil$.

\begin{lemma}[Uniform convergence sample size; finite version of Lemma~\ref{lem:uc}]\label{lem:uc:finite}
Let \Hh be finite, let $P$ be any distribution over $\XX\times\{0,1\}$, and let $\uptau,\delta\in(0,1)$.
If $m\ge\mucfin{\uptau}{\delta}$ and $S\sim P^m$, then with probability at least $1-\delta$ we have
$\abs{\aemprisk{S}{h}-\arisk{P}{h}}<\uptau$ for all $h\in\Hh$ simultaneously.
\end{lemma}
\begin{proof}
For a fixed $h\in\Hh$, Hoeffding's Inequality (Proposition~\ref{prop:Hoeffding}) gives
\begin{displaymath}
\prob{\abs{\aemprisk{S}{h}-\arisk{P}{h}}\ge\uptau}\le 2\naturalexp{-2m\uptau^2}\le\delta/\abs{\Hh}\,,
\end{displaymath}
where the last inequality holds because $m\ge\frac{1}{2\uptau^2}\ln\frac{2\abs{\Hh}}{\delta}$.
The claim follows from the union bound over the $\abs{\Hh}$ hypotheses.
\end{proof}

\paragraph{Which Arguments Need to Be Revisited.}
Before we proceed, let us clarify which parts of the main text depend on the hypothesis space.
Fact~\ref{fact:RCN-hypotheses-ordering}, Lemma~\ref{lem:good}, Lemma~\ref{lem:characterization}, Corollary~\ref{cor:characterization:pb}, Lemma~\ref{lem:minority}, Lemma~\ref{CorAlgo4}, and Lemma~\ref{lem:Delta-lower} make no assumption on the size or on the VC dimension of \Hh and therefore hold as stated for a finite \Hh.
In all the other proofs the hypothesis space is used in only two places.
The first one is Lemma~\ref{lem:uc}, which guarantees that every sample that an algorithm draws is uniformly good with the required probability; with the sample size of (\ref{eq:mucfin}) this role is now played by Lemma~\ref{lem:uc:finite}.
The second one is the bound on $\muc{\cdot}{\cdot}$ that follows (\ref{eq:muc}), which we use for counting examples.
Consequently, the arguments about correctness, termination, and the number of ERM computations are the same as in the main part and they hold on events of the same probability.
For this reason in the proofs below we only indicate which argument applies and we redo the calculation for the number of examples.

\subsection{Background Results}

\begin{theorem}[\citealp{Noise:Misclassification}; finite version of Theorem~\ref{thm:upper-al:iterations-and-sample-size} and Corollary~\ref{cor:upper-al:ineq}]\label{thm:upper-al:finite}
Let \Hh be finite with $\Cc\subseteq\Hh$, and let $\eta\in[0,1/2)$ be the noise rate.
With probability at least $1-\delta$, Algorithm~\ref{algo:noise:upperbound} halts within $r^\star$ rounds, the value $\eta_b$ that it returns satisfies $\eta<\eta_b<1/2$ and $1-2\eta_b\ge\frac14(1-2\eta)$, and the total number of examples is less than
\begin{displaymath}
r^\star+\frac{512}{3(1-2\eta)^2}\ln\frac{8\abs{\Hh}}{\delta(1-2\eta)}
=\OO{\frac{1}{(1-2\eta)^2}\left(\ln\abs{\Hh}+\ln\frac{1}{\delta(1-2\eta)}\right)}.
\end{displaymath}
\end{theorem}
\begin{proof}
Let $t_r=2^{-(r+2)}$.
By Lemma~\ref{lem:uc:finite}, the sample of round $r$ fails to be uniformly $t_r$-good with probability at most $\delta 2^{-r}$, so all samples are uniformly good with probability at least $1-\delta$.
On this event, correctness and termination within $r^\star$ rounds follow as in the proof of Theorem~\ref{thm:upper-al:iterations-and-sample-size}, and $1-2\eta_b\ge\frac14(1-2\eta)$ follows as in the proof of Corollary~\ref{cor:upper-al:ineq}.

\emph{Sample size.}
By (\ref{eq:mucfin}), the sample of round $r$ has
$m_r=\mucfin{t_r}{\delta 2^{-r}}=\left\lceil 2^{2r+3}\ln\frac{2^{r+1}\abs{\Hh}}{\delta}\right\rceil$
examples.
Since $r^\star<2+\lg(1-2\eta)^{-1}$ we have $2^{r^\star}<4/(1-2\eta)$.
Hence, for $r\le r^\star$, $2^{r+1}<8/(1-2\eta)$, and
$\sum_{r=1}^{r^\star}2^{2r+3}<\frac{32}{3}\,4^{r^\star}<\frac{512}{3(1-2\eta)^2}$.
Therefore
\begin{displaymath}
\sum_{r=1}^{r^\star}m_r<r^\star+\frac{512}{3(1-2\eta)^2}\ln\frac{8\abs{\Hh}}{\delta(1-2\eta)}\,.
\end{displaymath}
The asymptotic form follows because $r^\star<2+\lg(1-2\eta)^{-1}$ and $\ln\abs{\Hh}\ge\ln 2$.
\end{proof}

\begin{corollary}[Minimizing disagreements; finite version of Corollary~\ref{cor:erm-uc}]\label{cor:erm-uc:finite}
Let \Hh be finite with $\Cc\subseteq\Hh$, let $0\le\eta\le\eta_b<1/2$, and let $\varepsilon,\delta\in(0,1)$.
With probability at least $1-\delta$ over a sample $S$ of
\begin{displaymath}
\mucfin{\varepsilon(1-2\eta_b)/2}{\delta}=\left\lceil\frac{2}{\varepsilon^2(1-2\eta_b)^2}\ln\frac{2\abs{\Hh}}{\delta}\right\rceil
\end{displaymath}
examples from \rcnoracle, every $h_S\in\Hh$ that minimizes the disagreements with $S$ satisfies $\arisk{\oracle}{h_S}<\varepsilon$.
\end{corollary}
\begin{proof}
By Lemma~\ref{lem:uc:finite}, with probability at least $1-\delta$ the sample is uniformly $\uptau$-good for $\uptau=\varepsilon(1-2\eta_b)/2$.
Then Lemma~\ref{lem:good}(b) gives $\arisk{\oracle}{h_S}<2\uptau/(1-2\eta)=\varepsilon(1-2\eta_b)/(1-2\eta)\le\varepsilon$.
\end{proof}
Corollary~\ref{cor:erm-uc:finite} is Theorem~\ref{PACwnoise} of~\citet{Noise:Misclassification}.

\subsection{Isolating the Noise Rate}

\begin{lemma}[Isolating the noise rate with a single sample; finite version of Lemma~\ref{lem:samples:algorithm:noise-isolation:direct}]\label{lem:isolation:finite}
Let \Hh be finite with $\Cc\subseteq\Hh$, and let $\xi,\delta\in(0,1)$.
With probability at least $1-\delta$, Algorithm~\ref{algo:noise:bounded:direct} returns an interval $\mathcal{I}\subseteq[0, 1/2]$ of length at most $\xi$ that contains the noise rate $\eta$.
The algorithm performs a single ERM computation and uses
\begin{displaymath}
\mucfin{\xi/2}{\delta}=\left\lceil\frac{2}{\xi^2}\ln\frac{2\abs{\Hh}}{\delta}\right\rceil
\end{displaymath}
examples.
\end{lemma}
\begin{proof}
By Lemma~\ref{lem:uc:finite}, the sample $S$ is uniformly $(\xi/2)$-good with probability at least $1-\delta$.
On this event the argument is the same as in the proof of Lemma~\ref{lem:samples:algorithm:noise-isolation:direct}, because that proof uses only Lemma~\ref{lem:good}(a) on the uniformly good sample.
The number of examples is (\ref{eq:mucfin}) with $\uptau=\xi/2$.
\end{proof}

\subsection{Estimating the Prevalence}

\begin{lemma}[Guarantees and sample complexity of Algorithm~\ref{algo:upper-bound:denominator}; finite version of Lemma~\ref{lem:sample-complexity:upper-bound-denominator}]\label{lem:denominator:finite}
Let \Hh be finite with $\Cc\subseteq\Hh$, and let $\beta\in(0,1)$.
With probability at least $1-\delta$, the values $\eta_\ell$ and $\eta_u^{(AL)}$ returned by Algorithm~\ref{algo:upper-bound:denominator} satisfy $0\le\eta_\ell\le\eta<\eta_u^{(AL)}<1/2$, $\frac{1-2\eta}{1-2\eta_\ell}\ge\beta$, and $1-2\eta_u^{(AL)}\ge\frac14(1-2\eta)$.
On the same event, with $\nu=(1-\beta)(1-2\eta)$, the number of examples is less than
\begin{displaymath}
r^\star+1+\frac{512}{3(1-2\eta)^2}\ln\frac{16\abs{\Hh}}{\delta(1-2\eta)}+\frac{128}{\nu^2}\ln\frac{4\abs{\Hh}}{\delta}
=\OO{\frac{1}{\nu^2}\left(\ln\abs{\Hh}+\ln\frac{1}{\delta(1-2\eta)}\right)}.
\end{displaymath}
\end{lemma}
\begin{proof}
Algorithm~\ref{algo:upper-bound:denominator} calls Algorithm~\ref{algo:noise:upperbound} with failure probability $\delta/2$ and Algorithm~\ref{algo:noise:bounded:direct} with parameters $(2\uptau_{\max},\delta/2)$.
By Theorem~\ref{thm:upper-al:finite}, Lemma~\ref{lem:isolation:finite}, and the union bound, with probability at least $1-\delta$ both calls succeed.
On this event Lemma~\ref{CorAlgo4} gives $0\le\eta_\ell\le\eta$ and $\frac{1-2\eta}{1-2\eta_\ell}\ge\beta$, exactly as in the proof of Lemma~\ref{lem:sample-complexity:upper-bound-denominator}.

\emph{Number of examples.}
By Theorem~\ref{thm:upper-al:finite} with $\delta/2$ in the place of $\delta$, the call to Algorithm~\ref{algo:noise:upperbound} uses fewer than $r^\star+\frac{512}{3(1-2\eta)^2}\ln\frac{16\abs{\Hh}}{\delta(1-2\eta)}$ examples.
Since $\frac12-\eta_u^{(AL)}\ge\frac18(1-2\eta)$ and $\frac{1-\beta}{1+\beta}\ge\frac{1-\beta}{2}$, we have $\uptau_{\max}\ge\nu/16$.
Hence the call to Algorithm~\ref{algo:noise:bounded:direct} uses
$\mucfin{\uptau_{\max}}{\delta/2}\le 1+\frac{1}{2\uptau_{\max}^2}\ln\frac{4\abs{\Hh}}{\delta}\le 1+\frac{128}{\nu^2}\ln\frac{4\abs{\Hh}}{\delta}$
examples.
The asymptotic form follows from $\nu\le 1-2\eta$.
\end{proof}

\begin{lemma}[Guarantees and sample complexity of Algorithm~\ref{algo:lower-bound:pN-eta}; finite version of Lemma~\ref{lem:algo-complexity}]\label{lem:numerator:finite}
Let \Hh be finite with $\Cc\subseteq\Hh$, and let $\alpha\in(0,1)$.
With probability at least $1-\delta$, Algorithm~\ref{algo:lower-bound:pN-eta} returns a lower bound $\Delta_\ell$ satisfying $\alpha\Delta\le\Delta_\ell\le\Delta$ within
$K_\alpha=\left\lceil\lg\left(\frac{2-\alpha}{2p(1-2\eta)(1-\alpha)}\right)\right\rceil$
iterations.
On the same event, with $\nu=p(1-2\eta)(1-\alpha)$, it performs at most $K_\alpha$ ERM computations and the number of examples is less than
\begin{displaymath}
2K_\alpha+\frac{1024}{3\nu^2}\ln\frac{8\abs{\Hh}}{\delta\nu}
=\OO{\frac{1}{\nu^2}\left(\ln\abs{\Hh}+\ln\frac{1}{\delta\nu}\right)}.
\end{displaymath}
\end{lemma}
\begin{proof}
In iteration $i$ the call to Algorithm~\ref{algo:noise:bounded:direct} with parameters $(2\uptau_i,\delta 2^{-i}/2)$ succeeds, by Lemma~\ref{lem:isolation:finite}, except with probability $\delta 2^{-i}/2$, and the \texttt{Sample} step, which does not involve \Hh, succeeds except with probability $\delta 2^{-i}/2$.
Hence all iterations succeed with probability at least $1-\sum_{i\ge 1}\delta 2^{-i}=1-\delta$.
On this event we argue as in the proof of Lemma~\ref{lem:algo-complexity}: the algorithm stops within $K_\alpha$ iterations and Lemma~\ref{lem:Delta-lower} gives $\alpha\Delta\le\Delta_\ell\le\Delta$.

\emph{Number of examples.}
With $\uptau_i=2^{-3-i}$ we have $\frac{1}{2\uptau_i^2}=2^{2i+5}$.
By (\ref{eq:mucfin}), the call to Algorithm~\ref{algo:noise:bounded:direct} in iteration $i$ uses
$\mucfin{\uptau_i}{\delta 2^{-i}/2}=\left\lceil 2^{2i+5}\ln\frac{2^{i+2}\abs{\Hh}}{\delta}\right\rceil$
examples, and the \texttt{Sample} step uses $\left\lceil 2^{2i+5}\ln\frac{2^{i+2}}{\delta}\right\rceil$ examples; together these are fewer than $2+2^{2i+6}\ln\frac{2^{i+2}\abs{\Hh}}{\delta}$.
As in the proof of Lemma~\ref{lem:algo-complexity}, $2^{K_\alpha}<2/\nu$.
Hence, for $i\le K_\alpha$, $2^{i+2}<8/\nu$, and
$\sum_{i=1}^{K_\alpha}2^{2i+6}<\frac{256}{3}\,4^{K_\alpha}<\frac{1024}{3\nu^2}$.
Summing over $i\le K_\alpha$ gives the stated bound, and the asymptotic form follows because $K_\alpha<1+\lg(2/\nu)$.
\end{proof}

\begin{theorem}[Estimating the prevalence; finite version of Theorem~\ref{thm:prevalence}]\label{thm:prevalence:finite}
Let \Hh be finite with $\Cc\subseteq\Hh$, let the noise rate be $\eta\in[0,1/2)$, let $p\in(0,1/2)$ be the prevalence, and let $\delta\in(0,1)$ and $\alpha,\beta\in(0,1)$.
Run Algorithm~\ref{algo:upper-bound:denominator} with $(\beta,\delta/2)$ to obtain $\eta_\ell$ and $\eta_u^{(AL)}$, run Algorithm~\ref{algo:lower-bound:pN-eta} with $(\alpha,\delta/2)$ to obtain $\Delta_\ell$, and let
$p_b:=\frac{\Delta_\ell}{1-2\eta_\ell}$ and $p_u:=\frac{\Delta_\ell}{\alpha\left(1-2\eta_u^{(AL)}\right)}$.
With probability at least $1-\delta$,
\begin{displaymath}
\alpha\beta\,p\;\le\;p_b\;\le\;p\;<\;p_u\;\le\;\frac{4}{\alpha\beta}\,p_b\,,
\end{displaymath}
and, in addition, $\eta_\ell\le\eta<\eta_u^{(AL)}$ and $1-2\eta_u^{(AL)}\ge\frac14(1-2\eta)$.
On the same event, with $\nu=\min\{1-\beta,\,p(1-\alpha)\}\cdot(1-2\eta)$, the number of examples is less than
\begin{displaymath}
r^\star+1+2K_\alpha+\frac{640}{\nu^2}\ln\frac{32\abs{\Hh}}{\delta\nu}
=\OO{\frac{1}{\nu^2}\left(\ln\abs{\Hh}+\ln\frac{1}{\delta\nu}\right)},
\end{displaymath}
and the number of ERM computations is at most $r^\star+1+K_\alpha$, with $K_\alpha$ as in Lemma~\ref{lem:numerator:finite}.
\end{theorem}
\begin{proof}
By Lemma~\ref{lem:denominator:finite}, Lemma~\ref{lem:numerator:finite}, and the union bound, with probability at least $1-\delta$ the conclusions of both lemmas hold, each with $\delta/2$ in the place of $\delta$.
On this event the bounds on $p_b$ and $p_u$ and the number of ERM computations follow exactly as in the proof of Theorem~\ref{thm:prevalence}, which uses only these conclusions and Lemma~\ref{lem:minority}.

\emph{Number of examples.}
Let $\nu_1=(1-\beta)(1-2\eta)$ and $\nu_2=p(1-\alpha)(1-2\eta)$, so that $\nu=\min\{\nu_1,\nu_2\}\le 1-2\eta$.
By Lemmas~\ref{lem:denominator:finite} and~\ref{lem:numerator:finite} with $\delta/2$ in the place of $\delta$, the number of examples is less than
\begin{displaymath}
r^\star+1+\frac{512}{3(1-2\eta)^2}\ln\frac{32\abs{\Hh}}{\delta(1-2\eta)}+\frac{128}{\nu_1^2}\ln\frac{8\abs{\Hh}}{\delta}
+2K_\alpha+\frac{1024}{3\nu_2^2}\ln\frac{16\abs{\Hh}}{\delta\nu_2}\,.
\end{displaymath}
Each of the three logarithms is at most $\ln\frac{32\abs{\Hh}}{\delta\nu}$, each of $(1-2\eta)^{-2}$, $\nu_1^{-2}$, $\nu_2^{-2}$ is at most $\nu^{-2}$, and $\frac{512}{3}+128+\frac{1024}{3}=640$.
\end{proof}

\subsection{PAC Imbalanced Learning}

\begin{theorem}[PAC imbalanced learning through noise isolation; finite version of Theorem~\ref{thm:main}]\label{thm:main:finite}
Let \Hh be finite with $\Cc\subseteq\Hh$, let the noise rate be $\eta\in[0,1/2)$, let $p\in(0,1/2)$ be the prevalence, and let $\varepsilon,\delta,\gamma,\vartheta\in(0,1)$ and $\alpha,\beta\in(0,1)$.
With probability at least $1-\delta$, Algorithm~\ref{algo:main} returns a hypothesis $h$ such that
\begin{displaymath}
\arisk{\oracle}{h}<\varepsilon,\quad\arecall{\oracle}{h}\ge 1-\gamma,\quad\aprecision{\oracle}{h}\ge 1-\vartheta\,.
\end{displaymath}
On the same event, with $\varepsilon_0=\min\{\varepsilon,\alpha\beta\gamma p,\alpha\beta\vartheta p\}$ and $\nu=\min\{1-\beta,\,p(1-\alpha)\}\cdot(1-2\eta)$, the number of examples is less than
\begin{displaymath}
r^\star+2+2K_\alpha+\frac{32}{\varepsilon_0^2(1-2\eta)^2}\ln\frac{6\abs{\Hh}}{\delta}+\frac{640}{\nu^2}\ln\frac{48\abs{\Hh}}{\delta\nu}\,,
\end{displaymath}
which is
\begin{displaymath}
\OO{\frac{\ln\abs{\Hh}+\ln\frac1\delta}{\varepsilon_0^2(1-2\eta)^2}+\frac{\ln\abs{\Hh}+\ln\frac{1}{\delta\nu}}{\nu^2}},
\end{displaymath}
and the number of ERM computations is at most $r^\star+2+K_\alpha$.
The algorithm is given neither the noise rate nor the prevalence.
\end{theorem}
\begin{proof}
The first two lines of Algorithm~\ref{algo:main} are the procedure of Theorem~\ref{thm:prevalence:finite} with confidence parameter $2\delta/3$.
By Theorem~\ref{thm:prevalence:finite}, with probability at least $1-2\delta/3$ we have $\alpha\beta p\le p_b\le p$, $\eta<\eta_u^{(AL)}<1/2$, and $1-2\eta_u^{(AL)}\ge\frac14(1-2\eta)$.
By Lemma~\ref{lem:uc:finite}, applied conditionally on the outcome of the first two lines, with probability at least $1-\delta/3$ the final sample is uniformly $\uptau$-good.
On the intersection of these events, which has probability at least $1-\delta$, the three guarantees follow exactly as in the proof of Theorem~\ref{thm:main}, through Lemma~\ref{lem:good}(b) and Corollary~\ref{cor:characterization:pb}.

\emph{Number of examples.}
By Theorem~\ref{thm:prevalence:finite} with $2\delta/3$ in the place of $\delta$, the first two lines use fewer than $r^\star+1+2K_\alpha+\frac{640}{\nu^2}\ln\frac{48\abs{\Hh}}{\delta\nu}$ examples.
For the final sample, $\uptau=\varepsilon_1\left(1-2\eta_u^{(AL)}\right)/2\ge\varepsilon_0(1-2\eta)/8$, so by (\ref{eq:mucfin})
\begin{displaymath}
\mucfin{\uptau}{\delta/3}\le 1+\frac{1}{2\uptau^2}\ln\frac{6\abs{\Hh}}{\delta}\le 1+\frac{32}{\varepsilon_0^2(1-2\eta)^2}\ln\frac{6\abs{\Hh}}{\delta}\,.
\end{displaymath}
The first two lines perform at most $r^\star+1+K_\alpha$ ERM computations and the last line performs one.
\end{proof}

\begin{corollary}[Sample size of Algorithm~\ref{algo:main} for $\alpha=\beta=1/2$; finite version of Corollary~\ref{cor:main}]\label{cor:main:finite}
Let \Hh be finite with $\Cc\subseteq\Hh$ and let $\varepsilon_\star=\min\{\varepsilon,\gamma p,\vartheta p\}$.
With $\alpha=\beta=1/2$, Algorithm~\ref{algo:main} satisfies the guarantees of Theorem~\ref{thm:main:finite} using fewer than
\begin{displaymath}
r^\star+2+2K_{1/2}+\frac{3072}{\varepsilon_\star^2(1-2\eta)^2}\ln\frac{96\abs{\Hh}}{\delta p(1-2\eta)}
=\OO{\frac{\ln\abs{\Hh}+\ln\frac{1}{\delta p(1-2\eta)}}{\varepsilon_\star^2(1-2\eta)^2}}
\end{displaymath}
examples and $\OO{\lg\frac{1}{p(1-2\eta)}}$ ERM computations, where $K_{1/2}=\left\lceil\lg\frac{3}{2p(1-2\eta)}\right\rceil$.
\end{corollary}
\begin{proof}
For $\alpha=\beta=1/2$ we have $\varepsilon_0=\min\{\varepsilon,\gamma p/4,\vartheta p/4\}\ge\varepsilon_\star/4$ and, since $p<1/2$, $\nu=\frac12p(1-2\eta)$.
As $\gamma,\vartheta<1$ we have $\varepsilon_\star<p$, hence $\nu>\varepsilon_\star(1-2\eta)/2$.
Therefore $\frac{32}{\varepsilon_0^2(1-2\eta)^2}\le\frac{512}{\varepsilon_\star^2(1-2\eta)^2}$ and $\frac{640}{\nu^2}<\frac{2560}{\varepsilon_\star^2(1-2\eta)^2}$, while $\ln\frac{6\abs{\Hh}}{\delta}\le\ln\frac{48\abs{\Hh}}{\delta\nu}=\ln\frac{96\abs{\Hh}}{\delta p(1-2\eta)}$.
The claim follows from Theorem~\ref{thm:main:finite}, since $512+2560=3072$.
\end{proof}

\subsection{Isolating the Noise Rate by Subdivision}

\begin{lemma}[Isolate noise by subdivision; finite version of Lemma~\ref{lem:samples:algorithm:noise-isolation}]\label{lem:subdivision:finite}
Let \Hh be finite with $\Cc\subseteq\Hh$, let $\xi\in(0,1/2)$ and $\delta\in(0,1)$, and let $J=\left\lceil\lg(1/\xi)\right\rceil\ge 2$.
Algorithm~\ref{algo:noise:bounded:iterative} performs exactly $J-1$ rounds, hence $J-1$ ERM computations, and it returns an interval $\mathcal{I}\subseteq[0,1/2]$ of length $2^{-J}\in(\xi/2,\xi]$.
With probability at least $1-\delta$, the noise rate $\eta$ belongs to the returned interval $\mathcal{I}$.
The total number of examples $M=\sum_{j=1}^{J-1}m_j$ is deterministic and satisfies
\begin{displaymath}
M<J+\frac{128}{3\,\xi^2}\ln\frac{2J\abs{\Hh}}{\delta}=\OO{\frac{1}{\xi^2}\left(\ln\abs{\Hh}+\ln\frac{1}{\delta}+\ln\lg\frac{1}{\xi}\right)},
\end{displaymath}
and, if in addition $\xi\le 1/4$, then $M\ge\frac{8}{\xi^2}\ln\frac{2J\abs{\Hh}}{\delta}$.
\end{lemma}
\begin{proof}
The number of rounds and the length of the returned interval do not depend on \Hh.
By Lemma~\ref{lem:uc:finite} and the union bound, the samples $S_1,\ldots,S_{J-1}$ are all uniformly good, with $\uptau_j=2^{-(j+3)}$ in round $j$, with probability at least $1-(J-1)\delta/J>1-\delta$, and on this event the rest of the proof of Lemma~\ref{lem:samples:algorithm:noise-isolation} goes through unchanged.

\emph{Number of examples.}
By (\ref{eq:mucfin}), $m_j=\mucfin{\uptau_j}{\delta/J}=\left\lceil 2^{2j+5}\ln\frac{2J\abs{\Hh}}{\delta}\right\rceil$.
We use $\sum_{j=1}^{J-1}4^j=(4^J-4)/3$ and $1/\xi^2\le 4^J<4/\xi^2$, which follows from $\xi/2<2^{-J}\le\xi$.
Hence
\begin{displaymath}
M<(J-1)+32\cdot\frac{4^J-4}{3}\ln\frac{2J\abs{\Hh}}{\delta}<J+\frac{128}{3\,\xi^2}\ln\frac{2J\abs{\Hh}}{\delta}\,.
\end{displaymath}
If $\xi\le 1/4$ then $4^J\ge 16$, so $(4^J-4)/3\ge 4^J/4\ge 1/(4\xi^2)$ and
$M\ge 32\cdot\frac{4^J-4}{3}\ln\frac{2J\abs{\Hh}}{\delta}\ge\frac{8}{\xi^2}\ln\frac{2J\abs{\Hh}}{\delta}$.
For the asymptotic form, $\ln\frac{2J\abs{\Hh}}{\delta}=\ln\abs{\Hh}+\ln\frac1\delta+\ln(2J)$ and $J<1+\lg(1/\xi)$.
\end{proof}

For comparison, Lemma~\ref{lem:isolation:finite} gives $\left\lceil\frac{2}{\xi^2}\ln\frac{2\abs{\Hh}}{\delta}\right\rceil$ examples for the single-sample algorithm; for $\xi\le 1/4$ the subdivision algorithm therefore uses at least four times as many examples up to rounding, together with the additional term of order $\xi^{-2}\ln J$.

\end{document}